\documentclass[10pt,twocolumn,letterpaper]{article}

\PassOptionsToPackage{table}{xcolor}

\usepackage[pagenumbers]{cvpr} %

\usepackage{microtype}

\renewcommand{\paragraph}[1]{\vspace{.5em}\noindent\textbf{#1.}}

\usepackage{float}
\usepackage{multirow}
\usepackage{adjustbox}

\definecolor{best}{RGB}{252,152,152}    %
\definecolor{second}{RGB}{252,204,152}  %
\definecolor{third}{RGB}{252,248,172}   %

\newcommand{\Best}[1]{\cellcolor{best}#1}
\newcommand{\Second}[1]{\cellcolor{second}#1}
\newcommand{\Third}[1]{\cellcolor{third}#1}

\newcommand{\BestCap}[1]{\begingroup\setlength{\fboxsep}{1pt}\colorbox{best}{#1}\endgroup}
\newcommand{\SecondCap}[1]{\begingroup\setlength{\fboxsep}{1pt}\colorbox{second}{#1}\endgroup}
\newcommand{\ThirdCap}[1]{\begingroup\setlength{\fboxsep}{1pt}\colorbox{third}{#1}\endgroup}

\newcommand{\Diff}[2]{%
  #1\,{\scriptsize\textbf{#2}}%
}

\newcommand{\CBottomrule}{\bottomrule}
\newcommand{\CSpecialrule}{\specialrule{\lightrulewidth}{0pt}{0pt}}
\newcommand{\TablePad}{0.30em}
\newcommand{\TableHeadPad}{0.40em}
\makeatletter
\newsavebox{\TabBodyStrut}
\newif\ifTabBody
\newcommand{\TabStrut}{%
  \sbox\TabBodyStrut{\vrule\@width\z@
    \@height\dimexpr\fontcharht\font`\0+\TablePad\relax \@depth\TablePad}%
  \setbox\strutbox\hbox{\vrule\@width\z@
    \@height\dimexpr\fontcharht\font`\0+\TableHeadPad\relax \@depth\TableHeadPad}%
  \def\arraystretch{1}\global\TabBodyfalse}
\let\TabOrigMidrule\midrule
\def\midrule{\ifTabBody\expandafter\TabOrigMidrule\else\expandafter\TabHeadRule\fi}
\def\TabHeadRule{\TabOrigMidrule
  \noalign{\global\TabBodytrue\global\setbox\@arstrutbox\copy\TabBodyStrut}}
\let\TabStrutHook\relax
\AtBeginEnvironment{table}{\let\TabStrutHook\TabStrut}
\AtBeginEnvironment{table*}{\let\TabStrutHook\TabStrut}
\AtBeginEnvironment{tabular}{\TabStrutHook}
\makeatother

\newcommand{\Hang}[2]{#1\rlap{#2}}
\newsavebox{\HdBox}
\newcommand{\HangOver}[3]{\sbox\HdBox{#3}\makebox[\wd\HdBox]{\makebox[0pt]{\Hang{#1}{#2}}}}
\makeatletter
\newcommand{\SetMaxWidth}[2]{\setlength{#1}{0pt}\@for\Hd@tmp:=#2\do{%
  \settowidth{\dimen@}{\Hd@tmp}\ifdim\dimen@>#1\setlength{#1}{\dimen@}\fi}}
\makeatother
\newlength{\ColMN}\newlength{\ColTT}\newlength{\ColDB}
\newcommand{\SceneWidths}{%
  \SetMaxWidth{\ColMN}{bicycle,garden,stump,room,counter,kitchen,bonsai,0000.0,00m00s}%
  \SetMaxWidth{\ColTT}{truck,train,0000.0,00m00s,\makebox[0.5\width]{\textbf{Tanks\&Temples}}}%
  \SetMaxWidth{\ColDB}{drjohnson,playroom,0000.0,00m00s,\makebox[0.5\width]{\textbf{Deep Blending}}}}

\definecolor{cvprblue}{rgb}{0.21,0.49,0.74}
\usepackage[pagebackref,breaklinks,colorlinks,allcolors=cvprblue]{hyperref}

\AtBeginDocument{%
}

\title{Painter's GS: Progressive Residual Learning for Gaussian Splatting}

\hypersetup{pdftitle={Painter's GS: Progressive Residual Learning for Gaussian Splatting},pdfauthor={Jongyoon Kim, Hyunbae Kim, Jungdam Won}}

\author{Jongyoon Kim\\
Seoul National University\\
{\tt\small jongyoon@imo.snu.ac.kr}
\and
Hyunbae Kim\\
Seoul National University\\
{\tt\small hyunbae@imo.snu.ac.kr}
\and
Jungdam Won\\
Seoul National University\\
{\tt\small jungdam@imo.snu.ac.kr}
}

\begin{document}

\twocolumn[{%
  \renewcommand\twocolumn[1][]{#1}%
  \maketitle
  \begin{center}
    \centering
    \includegraphics[width=\textwidth]{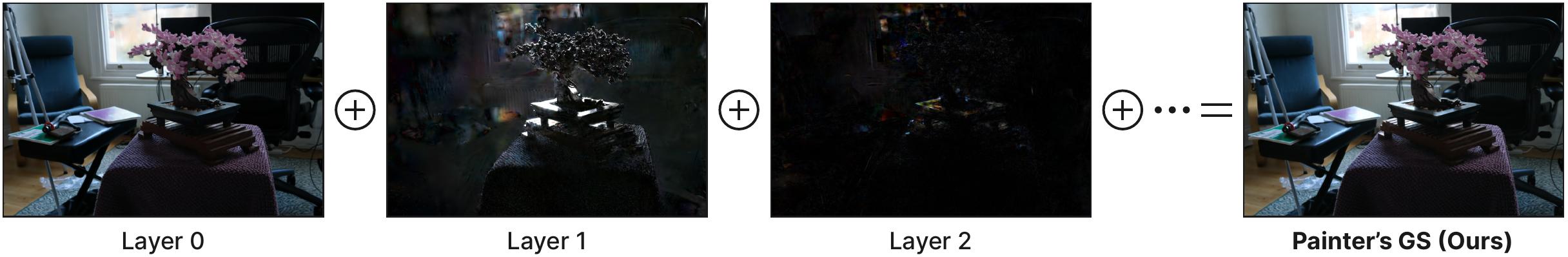}
    \captionof{figure}{\textbf{Painter's GS} progressively enhances a Gaussian
    splatting scene by compositing residual layers in image space ($\oplus$).
    Layer~0 builds on an existing Gaussian splatting method, and each upper
    layer models the errors left by the preceding layers, shown as
    $|\cdot| \times 5$.}
    \label{fig:teaser}
  \end{center}%
}]

\begin{abstract}
3D Gaussian Splatting (3DGS) has become a widely adopted framework for novel view synthesis, offering real-time rendering with high reconstruction quality. However, a single set of Gaussians often leaves residual errors in view-dependent appearance, fine details, and the global brightness and color of the image.
We present Painter's GS, a multi-layer framework that builds on any Gaussian splatting method and progressively reconstructs scenes from coarse structure to fine details.
Inspired by the Painter's Algorithm, our method keeps each layer as a separate set of Gaussians. Each layer is rendered in its own pass and composited in image space, so a new layer is not occluded by the preceding layers and can focus on their residual errors. To effectively learn these residuals, we introduce an MLP-based color correction module with a zero-centered sigmoid activation and an error-driven Gaussian initialization strategy.
Extensive experiments across multiple benchmarks demonstrate that our framework consistently improves diverse Gaussian splatting backbones without additional training iterations, establishing state-of-the-art performance.
Project page: \href{https://jonggul2.github.io/painters-gs/}{\texttt{https://jonggul2.github.io/painters-gs/}}
\end{abstract}

\section{Introduction}
\label{sec:intro}

Reconstructing photorealistic 3D scenes from multi-view images and synthesizing novel views are fundamental problems in computer vision and graphics. Neural Radiance Fields (NeRF)~\cite{Mildenhall2020NeRF} model scenes as continuous volumetric functions optimized via differentiable volume rendering, but this implicit formulation incurs substantial computational cost due to dense per-ray sampling and repeated neural network evaluation. 3D Gaussian Splatting (3DGS)~\cite{Kerbl2023GaussianSplatting} instead represents scenes as collections of anisotropic Gaussians with learnable position, shape (covariance), opacity, and color parameters. Combined with differentiable rasterization and adaptive density control, this formulation renders in real time while maintaining competitive reconstruction fidelity, and has been widely adopted for high-quality novel view synthesis.

A single set of Gaussians nevertheless leaves residual errors in view-dependent appearance, fine details, and global brightness and color, even after full optimization. Existing methods add primitives to correct these errors, but as long as the new primitives join the same 3D representation, they recover only part of the residual. In a single $\alpha$-blending pass, the dense primitives trained first occlude those added later, which weakens their gradients and leaves the residual under-optimized.

In this paper, we introduce \emph{Painter's GS}, a multi-layer approach that reconstructs a scene progressively, from coarse structure to fine details (\cref{fig:teaser}). As the name suggests, our approach draws inspiration from the classical \emph{Painter's Algorithm}~\cite{Newell1972PaintersAlgorithm}, which paints a scene layer by layer, and from widely used residual formulations~\cite{He2016ResNet, Zeghidour2022SoundStream}. Specifically, the base layer can be any Gaussian splatting method, and each upper layer is a separate set of 3D Gaussians trained to reconstruct the residual errors left by the preceding layers. Unlike existing methods, which render all Gaussians in a single $\alpha$-blending pass, we render each layer in its own pass and sum the resulting images. The preceding layers thus cannot occlude the upper layer or weaken its gradient (\cref{sec:ablation}). To effectively learn these residuals, we introduce an MLP-based color correction module with a zero-centered sigmoid activation and an error-driven initialization strategy for Gaussian positions.

We evaluate our method on Mip-NeRF360, Tanks\&Tem\-ples, and Deep Blending. It consistently improves every backbone, both in metrics and in visual quality, raising PSNR by 0.5, 0.5, and 0.3 on average. It further establishes a new state of the art on all three datasets. These gains come at little cost, as training requires no additional iterations and the extra layer adds about 1 to 2\,ms per frame. Ablation studies validate the multi-layer formulation and each technical component.
\section{Related Work}
\label{sec:related_work}

\subsection{Novel View Synthesis}
\label{sec:rw_nvs}

Neural Radiance Fields (NeRF)~\cite{Mildenhall2020NeRF} synthesize novel views by representing a scene as a continuous function that maps spatial coordinates and viewing directions to density and radiance, and rendering images by accumulating predicted radiance along camera rays. However, NeRF-based rendering typically requires numerous field evaluations per pixel, making both training and inference computationally expensive.
Subsequent work improves quality with anti-aliased, better-sampled volume rendering~\cite{Barron2021MipNeRF,Barron2022MipNeRF360,Barron2023ZipNeRF} and efficiency with explicit parameterizations such as voxel grids and multi-resolution hash encodings~\cite{FridovichKeil2022Plenoxels,Mueller2022InstantNGP}. Despite these advances, high-quality real-time rendering remains challenging within the volumetric ray-marching paradigm.

3D Gaussian Splatting (3DGS)~\cite{Kerbl2023GaussianSplatting} overcomes this limitation by representing a scene as an explicit set of anisotropic 3D Gaussians rendered through differentiable rasterization, achieving high-quality novel view synthesis in real time. It has since become the standard backbone for scene reconstruction.

\subsection{Extensions of 3D Gaussian Splatting}
\label{sec:rw_ext_3dgs}

Numerous works improve individual components of the 3DGS pipeline, and any of them can serve as a backbone for our method.

\paragraph{Densification and efficiency}
3DGS-MCMC~\cite{Kheradmand2024GSasMCMC} replaces heuristic densification rules with an MCMC sampling formulation.
Revising Densification~\cite{RotaBulo2024Revising} revisits densification criteria using image-space error signals, and Pixel-GS~\cite{Zhang2024PixelGS} performs density control with pixel-aware gradients.
Taming-3DGS~\cite{Mallick2024Taming3DGS} constrains densification to a given resource budget and accelerates training.
Mini-Splatting~\cite{Fang2024MiniSplatting} reorganizes Gaussian placement through densification and simplification.
Speedy-Splat~\cite{Hanson2025SpeedySplat} improves rendering speed via pruning and tile-based acceleration, and GaussianSpa~\cite{Zhang2025GaussianSpa} alternates optimization and sparsification to gradually impose sparsity during training.

\paragraph{Representations}
Mip-Splatting~\cite{Yu2024MipSplatting} mitigates aliasing under scale changes via an anti-aliased splatting formulation.
3D Student Splatting and Scooping (SSS)~\cite{Zhu2025StudentSplatting} replaces Gaussians with Student's $t$ components and allows both positive and negative opacity.
Deformable Beta Splatting (DBS)~\cite{Liu2025DBS} adopts deformable Beta kernels with bounded support and adaptive frequency control.
2D Gaussian Splatting~\cite{Huang20242DGS} replaces volumetric Gaussians with 2D oriented disks for geometric accuracy, and 3D-HGS~\cite{Li2025HGS} modifies the splatting kernel with a half-Gaussian formulation.
Scaffold-GS~\cite{Lu2024ScaffoldGS} introduces an anchor-based MLP parameterization to reduce spatial redundancy, and we build our residual layers on it.

\subsection{Residual Refinement}
\label{sec:rw_residual}

The methods closest to ours also target the residual errors of a Gaussian reconstruction. ResGS~\cite{Lyu2025ResGS} guides densification with residual signals, AuGS~\cite{Yang2026AuGS} inserts view-dependent primitives in high-error regions, and Frequency-Aware Decomposition~\cite{Lavi2026FreqGS} adds Gaussians with signed residual colors one frequency band at a time. In all of these, the scene is rendered in a single $\alpha$-blending pass. IBGS~\cite{Nguyen2025IBGS} adds its residual in image space, as we do, but predicts it with a CNN from neighboring training views at every frame. We instead keep each layer as a separate set of Gaussians, render it in its own pass, and composite the renderings in image space. The upper layer is thus a 3D representation of its own that the preceding layers cannot occlude.

\section{Preliminaries}
\label{sec:preliminaries}
\subsection{3D Gaussian Splatting}
\label{sec:prelim_3dgs}
3D Gaussian Splatting (3DGS)~\cite{Kerbl2023GaussianSplatting} represents a scene as a collection of
anisotropic 3D Gaussians, initialized from
Structure-from-Motion (SfM) points and densified during optimization. Each Gaussian is defined by its mean position $\boldsymbol{\mu}_i \in \mathbb{R}^3$, covariance matrix $\boldsymbol{\Sigma}_i \in \mathbb{R}^{3 \times 3}$, opacity $o_i \in [0,1]$, and color $\mathbf{c}_i \in \mathbb{R}^3$ modeled by spherical harmonics (SH) coefficients.

The projected 2D Gaussians are sorted by depth and accumulated front-to-back via $\alpha$-blending, yielding the
rendered color at pixel location $\hat{\mathbf{x}}$:
\begin{equation}
\label{eq:3dgs_blending}
\mathbf{C}(\hat{\mathbf{x}})
=
\sum_{i}\mathbf{c}_i\,w_i(\hat{\mathbf{x}}),
\end{equation}
where
\begin{equation}
\label{eq:blending_weight}
w_i(\hat{\mathbf{x}})
=
o_i\,
\hat{\mathcal{G}}_i(\hat{\mathbf{x}}-\hat{\boldsymbol{\mu}}_i)
\prod_{j=1}^{i-1}
\left(
1-o_j\,\hat{\mathcal{G}}_j(\hat{\mathbf{x}}-\hat{\boldsymbol{\mu}}_j)
\right)
\end{equation}
is the per-Gaussian blending weight, $\hat{\boldsymbol{\mu}}_i$ is the projected mean of
Gaussian $i$, and
$\hat{\mathcal{G}}_i(\cdot)$ denotes the projected 2D Gaussian on the image
plane.

\subsection{Scaffold-GS}
\label{sec:prelim_scaffold}
Scaffold-GS~\cite{Lu2024ScaffoldGS} predicts multiple 3D Gaussians from anchor points via tiny MLP decoders.
Each anchor $a$ has a position $\mathbf{x}_a$, a feature $\mathbf{f}_a$, a scaling factor $\mathbf{l}_a$, and $k$ offsets $\{\mathbf{O}_i\}_{i=0}^{k-1}$.
Given the camera position $\mathbf{x}_c$, the distance and viewing direction are defined as
\begin{equation}
\delta_{ac}=\lVert \mathbf{x}_a-\mathbf{x}_c\rVert_2,\qquad
\mathbf{d}_{ac}=\frac{\mathbf{x}_a-\mathbf{x}_c}{\lVert \mathbf{x}_a-\mathbf{x}_c\rVert_2}.
\end{equation}
The $k$ Gaussian positions spawned from anchor $a$ are obtained by
\begin{equation}
\{\boldsymbol{\mu}_0,\ldots,\boldsymbol{\mu}_{k-1}\}
=
\mathbf{x}_a + \{\mathbf{O}_0,\ldots,\mathbf{O}_{k-1}\} \odot \mathbf{l}_a,
\end{equation}
where $\odot$ denotes element-wise multiplication.
Given $(\mathbf{f}_a, \delta_{ac}, \mathbf{d}_{ac})$, an MLP $F$ predicts the Gaussian attributes:
\begin{equation}
\{o_i, \mathbf{c}_i, \mathbf{q}_i, \mathbf{s}_i\}_{i=0}^{k-1}
=
F(\mathbf{f}_a, \delta_{ac}, \mathbf{d}_{ac}).
\end{equation}
Here, $o_i$, $\mathbf{c}_i$, $\mathbf{q}_i$, and $\mathbf{s}_i$ denote the opacity, RGB color, rotation quaternion, and scale of the $i$-th Gaussian, respectively. After predicting these parameters, the scene is rendered using the same $\alpha$-blending as in 3DGS~\cite{Kerbl2023GaussianSplatting}. The anchors are densified during optimization, grown where gradients are large and pruned where opacity is low.
\section{Method}
\label{sec:method}

\begin{figure*}[t]
  \centering
  \includegraphics[width=\textwidth]{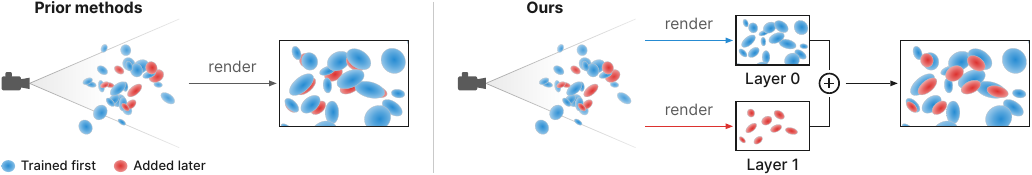}
  \caption{\textbf{Image-space compositing.} Existing methods render all
  Gaussians in a single $\alpha$-blending pass, where the primitives trained
  first occlude those added later. We keep the layers separate, render each in its
  own pass, and composite the renderings in image space.}
  \label{fig:rasterize}
\end{figure*}

\Cref{fig:teaser} shows an overview of Painter's GS. The final image $\mathbf{C}(\hat{\mathbf{x}})$ is composited from multiple layers of 3D Gaussians, 
\begin{equation}
\label{eq:composition}
\mathbf{C}(\hat{\mathbf{x}})
= \mathbf{C}^{(0)}(\hat{\mathbf{x}}) \oplus \mathbf{C}^{(1)}(\hat{\mathbf{x}}) \oplus \cdots \oplus \mathbf{C}^{(L-1)}(\hat{\mathbf{x}}),
\end{equation}
where $L$ is the number of layers, $\mathbf{C}^{(l)}(\hat{\mathbf{x}})$ is the image rendered by Layer $l$, obtained by \cref{eq:3dgs_blending}, and $\oplus$ denotes the image-space compositing operation (pixel-wise addition). We add layers progressively during training, each new layer trained to recover the residual left by the preceding layers. As layers accumulate, the residual becomes increasingly fine, yielding a coarse-to-fine representation of the scene. 
Note that the layers are composited in image space rather than merged into a single 3D representation (\cref{fig:rasterize}). This design prevents the Gaussians in a new layer from being occluded by those in the preceding layers, and lets that layer focus on the small residual that remains.
The technical details of each component are presented in the following sections.

\subsection{Base Layer}
\label{sec:layer0}

Layer~0, $\mathbf{C}^{(0)}$, is the base layer of Painter's GS and captures the overall structure of the scene. It can be constructed from any Gaussian splatting method, and in \cref{sec:results} we show that our progressive formulation improves every backbone we evaluate.

\subsection{Upper Layers}
\label{sec:upper_layers}

Each upper layer $\mathbf{C}^{(l)}$ ($l \geq 1$) models the residual left by the preceding layers. Like the base layer, the upper layers can be constructed from any Gaussian splatting method. We choose Scaffold-GS~\cite{Lu2024ScaffoldGS}, whose MLP-based color decoder is more flexible than SH coefficients in modeling small-magnitude, view-dependent residual corrections (\cref{sec:ablation}). Unlike the original Scaffold-GS, our color correction module uses a zero-centered variant of the standard $(0,1)$ sigmoid activation:
\begin{equation}
\mathbf{c}^{(l)} = \sigma(F_c(\cdot)) - 0.5,
\end{equation}
where $F_c(\cdot)$ denotes the color MLP and $\sigma$ the sigmoid function, so that each channel lies in $(-0.5, 0.5)$. This modification allows the upper layers to produce both positive and negative residual values and keeps them tightly bounded, matching the small residual left by the preceding layers. Positive responses add details onto the existing composite, whereas negative responses let the model (i.e., the painter) attenuate or correct regions that the preceding layers reconstructed incorrectly.
\subsection{Error-Driven Initialization}
\label{sec:error_init}

\begin{figure}[t]
  \centering
  \includegraphics[width=\columnwidth]{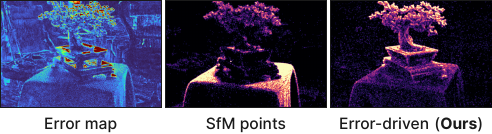}
  \caption{\textbf{Error-driven initialization.} The error map $e^{v}$, SfM
  points, and the anchors initialized from the highest $E_i$, when the upper layer is added.
  Each point set is shown as its projected density in one training view,
  normalized by its own count.}
  \label{fig:error_init}
\end{figure}

The initialization of Gaussian positions affects both performance and convergence. The common practice in Gaussian splatting is to initialize the positions from SfM points, a sparse point cloud of the scene obtained from the input images. This is effective for the base layer, which reconstructs the entire scene. The upper layers, however, reconstruct only the residual left by the preceding layers.

We instead place new primitives where the reconstruction error is largest. We compute a pixel-wise error map $e^{v}(\hat{\mathbf{x}})$ for each training view $v\in\mathcal{V}$ using the photometric terms $(1-\lambda)\mathcal{L}_1 + \lambda\mathcal{L}_{\mathrm{SSIM}}$ of our training loss (\cref{eq:loss}), evaluated between the composite rendering of the preceding layers and the ground truth. This map localizes the error in image space but not in 3D.

We therefore attribute the error to the Gaussians of the preceding layers, which are located in 3D. Weighting the pixel-wise error by the blending weight $w_i^{v}$ of each Gaussian (\cref{eq:blending_weight}) and summing over all training views and pixels gives its error contribution score $E_i$, which Revising Densification~\cite{RotaBulo2024Revising} uses to guide densification. Since layers are composited independently in image space, $w_i^{v}$ is computed using only the Gaussians of the same layer:
\begin{equation}
\label{eq:error_score}
E_i
=
\sum_{v\in\mathcal{V}}
\sum_{\hat{\mathbf{x}}}
w^{v}_i(\hat{\mathbf{x}})\,e^{v}(\hat{\mathbf{x}}).
\end{equation}
We initialize the new layer's anchors from the positions of the $N$ Gaussians with the highest scores $E_i$, rather than from SfM points (\cref{fig:error_init}).

\subsection{Progressive Training}
\label{sec:training}
We add the upper layers one at a time. Each upper layer is added once the preceding layers have captured the overall structure, and its anchors are initialized with our error-driven strategy (\cref{sec:error_init}). The layers are then optimized jointly. During this joint stage, the preceding layers are fine-tuned at a reduced learning rate, which keeps the residual stable. We adopt the loss of Scaffold-GS~\cite{Lu2024ScaffoldGS}, computed between the composite $\mathbf{C}(\hat{\mathbf{x}})$ and the ground-truth image:
\begin{equation}
\label{eq:loss}
\mathcal{L}
= (1-\lambda)\mathcal{L}_{1}
+ \lambda \mathcal{L}_{\mathrm{SSIM}}
+ \lambda_{\mathrm{vol}} \mathcal{L}_{\mathrm{vol}},
\end{equation}
where $\mathcal{L}_{1}$ denotes the pixel-wise $\ell_1$ reconstruction loss, $\mathcal{L}_{\mathrm{SSIM}}$ is the structural similarity (SSIM) loss, and $\mathcal{L}_{\mathrm{vol}}$ is a volume regularization term that penalizes large Gaussian scales in the upper layers to reduce excessive overlap.

\section{Experiments}

\begin{table*}[t]
  \caption{\textbf{Quantitative comparison on real-world datasets.} Cells are highlighted as \BestCap{best}, \SecondCap{second best}, and \ThirdCap{third best}.}

  \label{tab:quant_main}
  \centering

  \small

  \def\quantbody{%
  \begin{tabular}{l lcc lcc lcc}
  \toprule
  \textbf{Dataset}
  & \multicolumn{3}{c}{\textbf{Mip-NeRF360}}
  & \multicolumn{3}{c}{\textbf{Tanks\&Temples}}
  & \multicolumn{3}{c}{\textbf{Deep Blending}} \\
  \cmidrule(lr){2-4} \cmidrule(lr){5-7} \cmidrule(lr){8-10}
  \textbf{Method}
  & \HangOver{PSNR}{$\uparrow$}{00.00} & \Hang{SSIM}{$\uparrow$} & \Hang{LPIPS}{$\downarrow$}
  & \HangOver{PSNR}{$\uparrow$}{00.00} & \Hang{SSIM}{$\uparrow$} & \Hang{LPIPS}{$\downarrow$}
  & \HangOver{PSNR}{$\uparrow$}{00.00} & \Hang{SSIM}{$\uparrow$} & \Hang{LPIPS}{$\downarrow$} \\
  \midrule
  3DGS~\cite{Kerbl2023GaussianSplatting} & 29.38 & 0.880 & 0.167 & 23.89 & 0.851 & 0.170 & 29.77 & 0.902 & 0.241 \\
  \rowcolor{black!8}3DGS + \textbf{Painter's GS} & \Diff{30.04}{+0.66} & 0.884 & 0.157 & \Diff{24.17}{+0.28} & 0.852 & 0.162 & \Diff{29.94}{+0.17} & 0.905 & 0.238 \\
  Scaffold-GS~\cite{Lu2024ScaffoldGS} & 29.58 & 0.879 & 0.173 & 24.17 & 0.851 & 0.174 & 30.32 & 0.906 & 0.255 \\
  \rowcolor{black!8}Scaffold-GS + \textbf{Painter's GS} & \Diff{30.19}{+0.61} & 0.883 & 0.161 & \Diff{24.97}{+0.80} & 0.861 & 0.157 & \Second{\Diff{30.52}{+0.20}} & 0.907 & 0.249 \\
  Mip-Splatting~\cite{Yu2024MipSplatting} & 29.58 & 0.890 & 0.149 & 23.76 & 0.856 & 0.157 & 29.40 & 0.899 & 0.241 \\
  \rowcolor{black!8}Mip-Splatting + \textbf{Painter's GS} & \Diff{30.15}{+0.57} & 0.892 & 0.145 & \Diff{24.21}{+0.45} & 0.858 & 0.154 & \Diff{29.49}{+0.09} & 0.901 & 0.242 \\
  IBGS~\cite{Nguyen2025IBGS} & 30.20 & 0.890 & 0.153 & 24.82 & 0.867 & 0.148 & 29.97 & 0.907 & 0.240 \\
  \rowcolor{black!8}IBGS + \textbf{Painter's GS} & \Diff{30.39}{+0.19} & 0.892 & 0.150 & \Diff{25.03}{+0.21} & 0.865 & 0.150 & \Diff{30.20}{+0.23} & \Third{0.908} & 0.238 \\
  SSS~\cite{Zhu2025StudentSplatting} & 29.92 & 0.893 & 0.145 & 24.78 & 0.868 & 0.140 & 30.16 & 0.906 & 0.246 \\
  \rowcolor{black!8}SSS + \textbf{Painter's GS} & \Diff{30.41}{+0.49} & 0.895 & 0.143 & \Third{\Diff{25.24}{+0.46}} & 0.871 & 0.140 & \Third{\Diff{30.49}{+0.33}} & 0.907 & 0.248 \\
  3DGS-MCMC~\cite{Kheradmand2024GSasMCMC} & 29.85 & 0.896 & 0.145 & 24.61 & 0.869 & 0.146 & 29.89 & 0.906 & 0.238 \\
  \rowcolor{black!8}3DGS-MCMC + \textbf{Painter's GS} & \Diff{30.54}{+0.69} & \Third{0.899} & 0.141 & \Diff{25.23}{+0.62} & 0.870 & 0.146 & \Diff{30.28}{+0.39} & \Third{0.908} & 0.238 \\
  DBS (30k)~\cite{Liu2025DBS} & 30.05 & 0.893 & 0.145 & 24.65 & 0.866 & 0.145 & 29.78 & \Third{0.908} & 0.235 \\
  \rowcolor{black!8}DBS (30k) + \textbf{Painter's GS} & \Diff{30.61}{+0.56} & 0.897 & 0.140 & \Second{\Diff{25.35}{+0.70}} & 0.870 & 0.144 & \Diff{30.27}{+0.49} & \Second{0.909} & 0.235 \\
  AuGS~\cite{Yang2026AuGS} & \Third{30.63} & \Third{0.899} & 0.141 & 25.13 & \Best{0.873} & 0.142 & 30.11 & 0.907 & 0.232 \\
  \rowcolor{black!8}AuGS + \textbf{Painter's GS} & \Second{\Diff{30.75}{+0.12}} & \Second{0.900} & \Second{0.136} & \Best{\Diff{25.39}{+0.26}} & \Best{0.873} & \Third{0.137} & \Diff{30.17}{+0.06} & 0.907 & \Third{0.230} \\
  ResGS~\cite{Lyu2025ResGS} & 29.98 & 0.897 & \Second{0.136} & 24.28 & 0.866 & \Second{0.132} & 29.85 & 0.902 & \Second{0.227} \\
  \rowcolor{black!8}ResGS + \textbf{Painter's GS} & \Best{\Diff{30.80}{+0.82}} & \Best{0.903} & \Best{0.133} & \Diff{25.07}{+0.79} & \Best{0.873} & \Best{0.130} & \Best{\Diff{30.55}{+0.70}} & \Best{0.911} & \Best{0.219} \\
  \CBottomrule
  \end{tabular}%
  }%
  \setlength{\tabcolsep}{0pt}\sbox0{\quantbody}%
  \setlength{\tabcolsep}{\dimexpr(\textwidth-\wd0)/20\relax}%
  \quantbody
\end{table*}

\subsection{Experimental Setup}

\subsubsection{Datasets and Metrics}

We evaluate our method on seven scenes from Mip-NeRF360~\cite{Barron2022MipNeRF360}, two scenes from Tanks\&Temples~\cite{Knapitsch2017Tanks}, and two scenes from Deep Blending~\cite{Hedman2018DeepBlending}. Following recent work~\cite{Yu2024MipSplatting,Kheradmand2024GSasMCMC}, we downsample the original full-resolution Mip-NeRF360 images (4$\times$ for outdoor, 2$\times$ for indoor) to avoid the JPEG compression artifacts present in the released downscaled images, and adopt the standard 3DGS evaluation protocol~\cite{Kerbl2023GaussianSplatting} for train/test splitting. We report PSNR, SSIM~\cite{Wang2004SSIM}, and LPIPS~\cite{Zhang2018LPIPS} as quantitative metrics for image quality.

\subsubsection{Baselines}
\label{sec:baselines}

Since the base layer can be any Gaussian splatting method, we evaluate a diverse set of state-of-the-art methods both as base layers within our framework and as standalone baselines for comparison.
Specifically, we consider 3DGS~\cite{Kerbl2023GaussianSplatting}, Scaffold-GS~\cite{Lu2024ScaffoldGS}, Mip-Splatting~\cite{Yu2024MipSplatting}, IBGS~\cite{Nguyen2025IBGS}, SSS~\cite{Zhu2025StudentSplatting}, 3DGS-MCMC~\cite{Kheradmand2024GSasMCMC}, DBS~\cite{Liu2025DBS}, AuGS~\cite{Yang2026AuGS}, and ResGS~\cite{Lyu2025ResGS}. All baselines are reproduced in our environment. For DBS, whose reported model is selected by monitoring test-set metrics, we instead use its model at 30k iterations. The other baselines closely match their published results. The small discrepancies stem from run-to-run variance and from differences in setup, such as image downsampling, hardware, and whether metrics are computed on the rendered images in floating point or after saving them to PNG. We train and evaluate every method under the same protocol.

\subsubsection{Implementation Details}
\label{sec:implementation}

Each backbone uses the authors' official implementation and recommended hyperparameters, whether it serves as a baseline or as our base layer. The upper layers follow Scaffold-GS~\cite{Lu2024ScaffoldGS}, except for the zero-centered color activation of \cref{sec:upper_layers}. The loss weights in \cref{eq:loss} are $\lambda = 0.2$ and $\lambda_{\mathrm{vol}} = 0.01$ for all backbones.

All our results in \cref{tab:quant_main,tab:efficiency,tab:ablation} use two layers ($L = 2$). In the standard 30k schedule, we train the base layer alone for the first 15k iterations, then add Layer~1 and optimize both jointly for the remaining 15k. During the joint stage, anchor densification in Layer~1 is enabled until 25k, and the base layer's learning rates are scaled by 0.1 in the Mip-NeRF360 outdoor scenes and by 0.2 in the other scenes. Every result therefore uses the same number of iterations as its baseline. Further layers are studied only in \cref{sec:multi_layer}, where each enters at the end of the preceding schedule and adds 15k iterations.

For the error-driven initialization, we set $N$ to the number of SfM points in the scene. Following the same split as the learning rate, we place one anchor per selected Gaussian in the Mip-NeRF360 outdoor scenes and one to four in the others, with the extra anchors sampled inside Gaussians of higher $E_i$.

We accelerate training with the per-Gaussian backward strategy and the fused SSIM kernel from Taming-3DGS~\cite{Mallick2024Taming3DGS}, and the AccuTile scheme from Speedy-Splat~\cite{Hanson2025SpeedySplat} for tighter tile bounds, all while preserving the reconstruction quality. For rendering, we implement optimized CUDA kernels that share computation across layers. We also move computation from PyTorch into these kernels, so even a single layer renders faster. All experiments are conducted on a single NVIDIA RTX 6000 Ada GPU. The supplementary material reports these results per scene and shows the qualitative comparison of every backbone on each scene of \cref{fig:qualitative_results}.

\subsection{Quantitative Results}
\label{sec:results}

\Cref{tab:quant_main} presents the quantitative comparison. Our approach delivers consistent improvements across all evaluated backbones and datasets, with PSNR gains from +0.12 to +0.82 on Mip-NeRF360, +0.21 to +0.80 on Tanks\&Temples, and +0.06 to +0.70 on Deep Blending. SSIM and LPIPS follow the same trend, improving for every backbone on Mip-NeRF360 and for most on the other two datasets.

Beyond improving individual backbones, integrating our upper layer establishes new state-of-the-art performance.
The Painter's GS variants hold or tie the best value in every metric on all three datasets, with the best PSNR at 30.80 on Mip-NeRF360 and 30.55 on Deep Blending, both with ResGS as the base layer, and 25.39 on Tanks\&Temples with AuGS.
IBGS and AuGS already refine an existing reconstruction from its residual error and leave only a small residual for our upper layer, which still improves both backbones on all three datasets. A residual thus remains in every backbone, even after such refinement, and a separate layer recovers it.

\subsection{Qualitative Results}

\begin{figure*}[p]
  \centering
  \includegraphics[width=\textwidth]{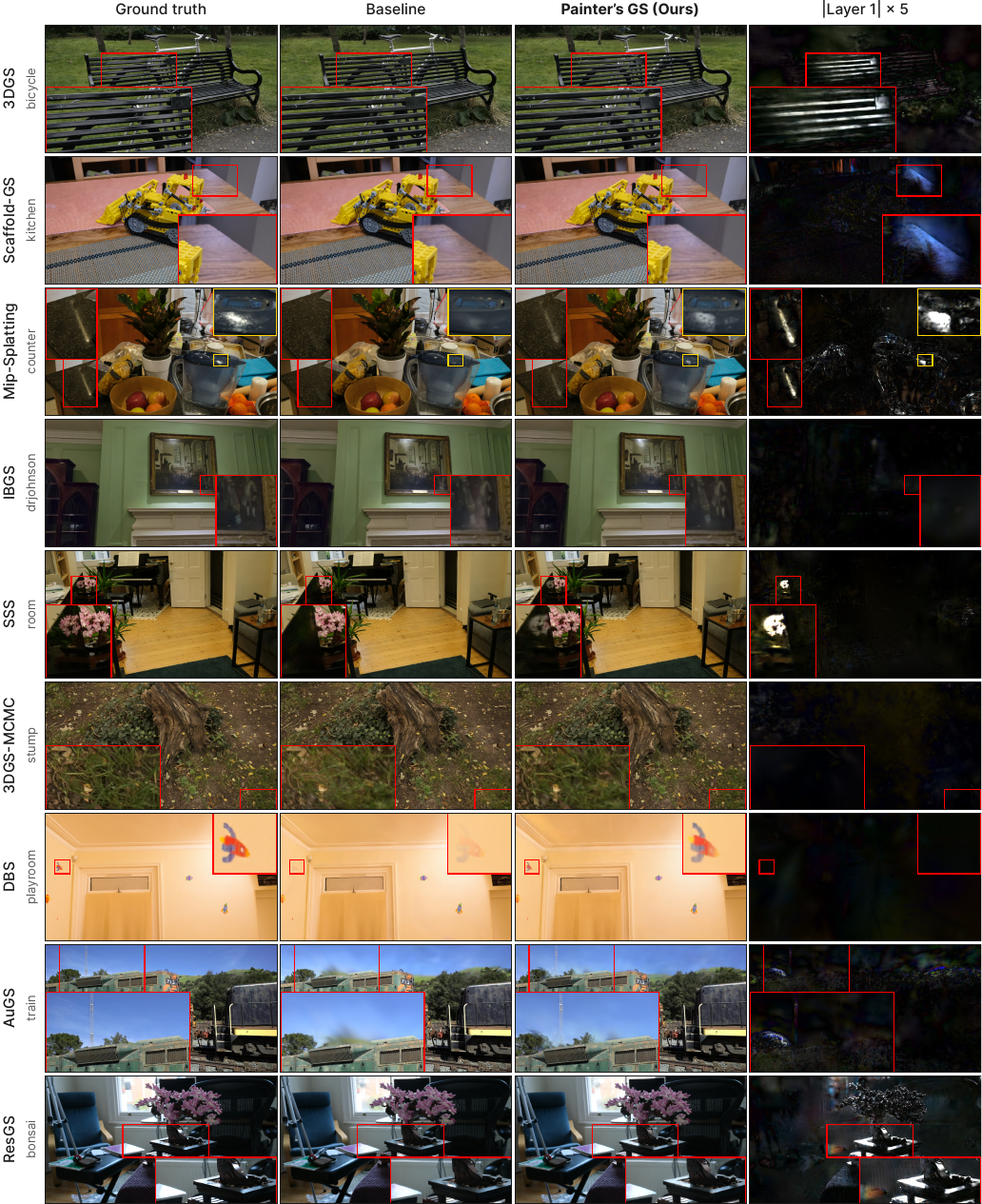}
  \caption{\textbf{Qualitative results.} Each row shows one
  method evaluated both as a standalone baseline and as the base layer within
  our framework. The scenes are from the Mip-NeRF360, Tanks\&Temples, and
  Deep Blending datasets. Layer~1 is shown as $|\text{Layer~1}| \times 5$.}
  \label{fig:qualitative_results}
\end{figure*}

\Cref{fig:qualitative_results} presents a qualitative comparison of all nine backbones, each evaluated on a different scene both as a standalone baseline and as the base layer within our framework. Layer~1 recovers view-dependent appearance, such as the specular highlights along the slats of the bench (3DGS), on the counter and the lid of the pitcher (Mip-Splatting), and on the bonsai stand (ResGS), as well as the light reflected on the table (Scaffold-GS) and the flowers reflected in the screen (SSS). Painter's GS also corrects content that the baseline reconstructs incorrectly, such as the distorted figures in the painting (IBGS) and the nearly erased rocket on the wall (DBS). It further captures fine details that the baseline blurs, such as the grass beside the stump (3DGS-MCMC) and the thin structures and trees behind the train (AuGS). Finally, across all scenes, it compensates for the global shifts in brightness and color that remain in the baseline. The supplementary video shows each baseline against our result along a novel-view trajectory, and Layer~1 rendered alone, which confirms that the corrections form a separate 3D representation consistent across views.

\begin{figure*}[t]
  \centering
  \includegraphics[width=\textwidth]{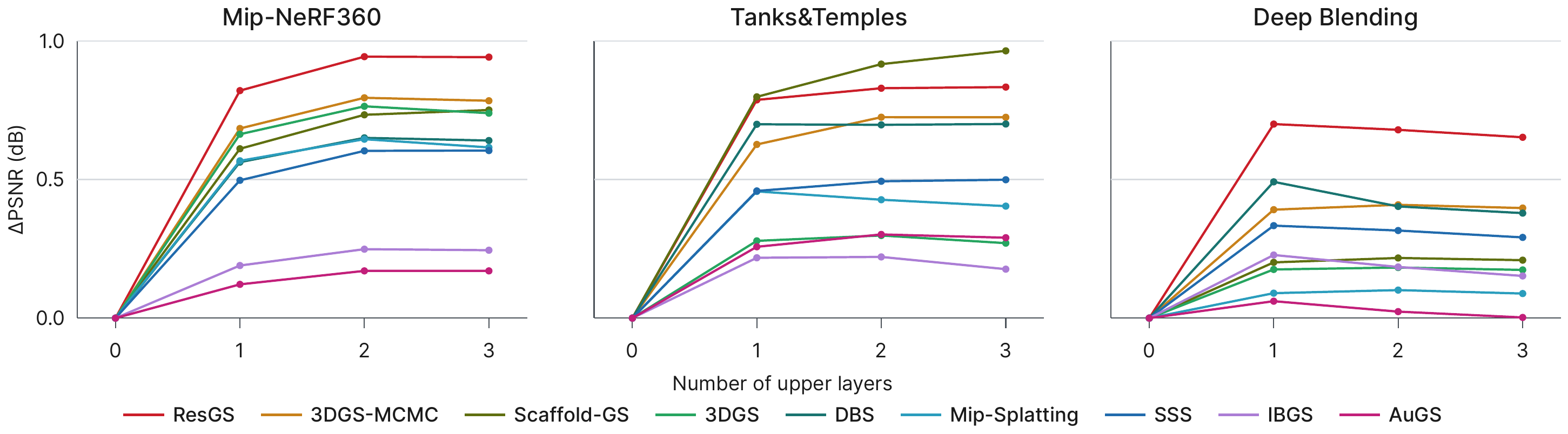}
  \caption{\textbf{Multi-layer analysis.} PSNR gain over the base layer as upper layers are progressively added, across three datasets.}
  \label{fig:multi_layer}
\end{figure*}

\subsection{Multi-Layer Analysis}
\label{sec:multi_layer}

\Cref{fig:multi_layer} shows the effect of progressively adding upper layers to the base layer (Layer~0). The trend is consistent across backbones and datasets. Introducing the first upper layer (Layer~1) leads to substantial improvement, while subsequent layers (Layer~2 and beyond) provide progressively smaller gains and add training and rendering cost. This supports our default two-layer configuration, indicating that one upper layer is enough to recover most of the residual.

\subsection{Efficiency}
\label{sec:efficiency}

\Cref{tab:efficiency} reports the cost of adding an upper layer. Because the layers are composited in image space, each layer requires its own rendering pass. Our renderer reduces this overhead with optimized kernels and cross-layer computation reuse (\cref{sec:implementation}). Even with the extra pass, the two-layer model renders faster under our renderer than the baselines do under the original renderer. This comparison, however, mixes two effects, since our renderer also accelerates the baselines. To isolate the cost of the added layer, we measure the baselines under our renderer as well. Under the same renderer, Layer~1 adds about 1 to 2\,ms per frame. Storage increases by only tens of megabytes. Training runs for the same number of iterations as the baseline. Each iteration is more expensive with the added layer, but our training accelerations compensate for the extra cost, so training is faster than the baseline on every backbone.

\begin{table}[t]
  \centering
  \caption{\textbf{Efficiency on Mip-NeRF360.} Rendering speed under the original renderer and ours, storage, and training time.}
  \label{tab:efficiency}

  \footnotesize

  \def\effbody{%
  \begin{tabular}{l cc cc}
  \toprule
  \multirow{2}{*}{\textbf{Method}}
  & \multicolumn{2}{c}{\Hang{FPS}{$\uparrow$}}
  & Storage & \multirow{2}{*}{\Hang{Train}{$\downarrow$}} \\
  \cmidrule(lr){2-3}
  & Original & Ours & \Hang{(MB)}{$\downarrow$} & \\
  \midrule
  3DGS~\cite{Kerbl2023GaussianSplatting} & 128.9 & 545.3 & 586.5 & 18m46s \\
  \rowcolor{black!8}\quad + \textbf{Painter's GS} & \phantom{0}80.9 & 309.7 & 644.0 & 14m33s \\
  Scaffold-GS~\cite{Lu2024ScaffoldGS} & 181.9 & 536.2 & 161.1 & 15m15s \\
  \rowcolor{black!8}\quad + \textbf{Painter's GS} & 118.8 & 331.2 & 224.2 & 10m21s \\
  Mip-Splatting~\cite{Yu2024MipSplatting} & 100.8 & 466.3 & 904.2 & 26m16s \\
  \rowcolor{black!8}\quad + \textbf{Painter's GS} & \phantom{0}69.1 & 270.8 & 957.1 & 21m12s \\
  IBGS~\cite{Nguyen2025IBGS} & \phantom{0}22.9 & \phantom{0}35.1 & 291.5 & 51m57s \\
  \rowcolor{black!8}\quad + \textbf{Painter's GS} & \phantom{0}21.4 & \phantom{0}33.7 & 338.2 & 44m43s \\
  SSS~\cite{Zhu2025StudentSplatting} & \phantom{0}71.8 & 259.7 & 516.2 & 42m59s \\
  \rowcolor{black!8}\quad + \textbf{Painter's GS} & \phantom{0}45.7 & 163.0 & 557.8 & 25m54s \\
  3DGS-MCMC~\cite{Kheradmand2024GSasMCMC} & \phantom{0}95.6 & 343.6 & 731.5 & 30m18s \\
  \rowcolor{black!8}\quad + \textbf{Painter's GS} & \phantom{0}61.1 & 195.0 & 792.8 & 22m19s \\
  DBS (30k)~\cite{Liu2025DBS} & 116.9 & 266.6 & 351.5 & 19m05s \\
  \rowcolor{black!8}\quad + \textbf{Painter's GS} & \phantom{0}83.4 & 198.9 & 393.1 & 16m28s \\
  AuGS~\cite{Yang2026AuGS} & \phantom{0}82.9 & 298.4 & 736.2 & 39m28s \\
  \rowcolor{black!8}\quad + \textbf{Painter's GS} & \phantom{0}60.9 & 182.1 & 816.8 & 35m57s \\
  ResGS~\cite{Lyu2025ResGS} & 112.5 & 450.5 & 622.1 & 19m56s \\
  \rowcolor{black!8}\quad + \textbf{Painter's GS} & \phantom{0}68.2 & 265.9 & 706.5 & 16m26s \\
  \CBottomrule
  \end{tabular}%
  }%

  \setlength{\tabcolsep}{0pt}\sbox0{\effbody}%
  \setlength{\tabcolsep}{\dimexpr(\columnwidth-\wd0)/10\relax}%
  \effbody
\end{table}

\subsection{Ablation Study}
\label{sec:ablation}

\begin{table*}[t]
  \centering
  \caption{\textbf{Ablation study on Mip-NeRF360.} All variants use ResGS as Layer~0. Cells are highlighted as \BestCap{best}, \SecondCap{second best}, and \ThirdCap{third best}.}
  \label{tab:ablation}

  \footnotesize

  \def\ablbody{%
  \begin{tabular}{l ccc cc cc}
  \toprule
  \multirow{2}{*}{\textbf{Method}}
  & \multirow{2}{*}{\Hang{PSNR}{$\uparrow$}}
  & \multirow{2}{*}{\Hang{SSIM}{$\uparrow$}}
  & \multirow{2}{*}{\Hang{LPIPS}{$\downarrow$}}
  & \multicolumn{2}{c}{\Hang{FPS}{$\uparrow$}}
  & \multirow{2}{*}{\Hang{Storage (MB)}{$\downarrow$}}
  & \multirow{2}{*}{\Hang{Train}{$\downarrow$}} \\
  \cmidrule(lr){5-6}
  & & & & Original & Ours & & \\
  \midrule
  ResGS~\cite{Lyu2025ResGS} & 29.98 & 0.897 & 0.136 & 112.5 & 450.5 & 622.1 & 19m56s \\
  ResGS (matched storage) & 30.01 & 0.897 & \Third{0.134} & 101.6 & 397.8 & 706.8 & 22m09s \\
  \CSpecialrule
  3D $\alpha$-blending & 30.12 & 0.901 & 0.136 & \phantom{0}82.2 & 380.3 & 668.1 & 14m53s \\
  SH color (3DGS) & 30.42 & 0.899 & \Third{0.134} & \phantom{0}67.9 & 312.9 & 768.1 & 16m21s \\
  Color range $(0,1)$ & 30.14 & 0.901 & 0.136 & \phantom{0}79.1 & 379.3 & 664.9 & 15m03s \\
  Color range $(-1,1)$ & \Third{30.61} & \Second{0.902} & \Third{0.134} & \phantom{0}72.5 & 313.3 & 689.5 & 15m59s \\
  SfM init & 30.54 & \Second{0.902} & 0.135 & \phantom{0}71.5 & 301.3 & 679.7 & 15m40s \\
  Matched anchor count & \Second{30.64} & \Second{0.902} & 0.135 & \phantom{0}71.1 & 288.1 & 681.4 & 15m55s \\
  Base LR $\times 0$ (frozen) & 30.43 & 0.896 & 0.140 & \phantom{0}64.2 & 222.8 & 815.7 & 17m35s \\
  Base LR $\times 1$ (unchanged) & 30.59 & 0.899 & \Best{0.133} & \phantom{0}91.4 & 345.8 & 609.8 & 14m42s \\
  \CSpecialrule
  \rowcolor{black!8}ResGS + \textbf{Painter's GS (Full)} & \Best{30.80} & \Best{0.903} & \Best{0.133} & \phantom{0}68.2 & 265.9 & 706.5 & 16m26s \\
  \CBottomrule
  \end{tabular}%
  }%
  \setlength{\tabcolsep}{0pt}\sbox0{\ablbody}%
  \setlength{\tabcolsep}{\dimexpr(\textwidth-\wd0)/16\relax}%
  \ablbody
\end{table*}

We ablate one component of the full model at a time, using ResGS~\cite{Lyu2025ResGS} as the base layer on the Mip-NeRF360 dataset. Given the consistent gains on every backbone and dataset in \cref{tab:quant_main}, we expect the same conclusions on the other backbones and datasets. We report rendering quality (PSNR, SSIM, LPIPS) alongside rendering speed under both renderers, storage, and training time in \cref{tab:ablation}.

\paragraph{Matched storage}
To check that the improvement is not simply a matter of capacity, we lower the densification threshold of ResGS per scene until it matches our two-layer model in storage. At matched storage (706.8 vs.\ 706.5\,MB), ResGS still falls short of ours in PSNR (30.01 vs.\ 30.80).

\begin{figure}[t]
  \centering
  \includegraphics[width=\columnwidth]{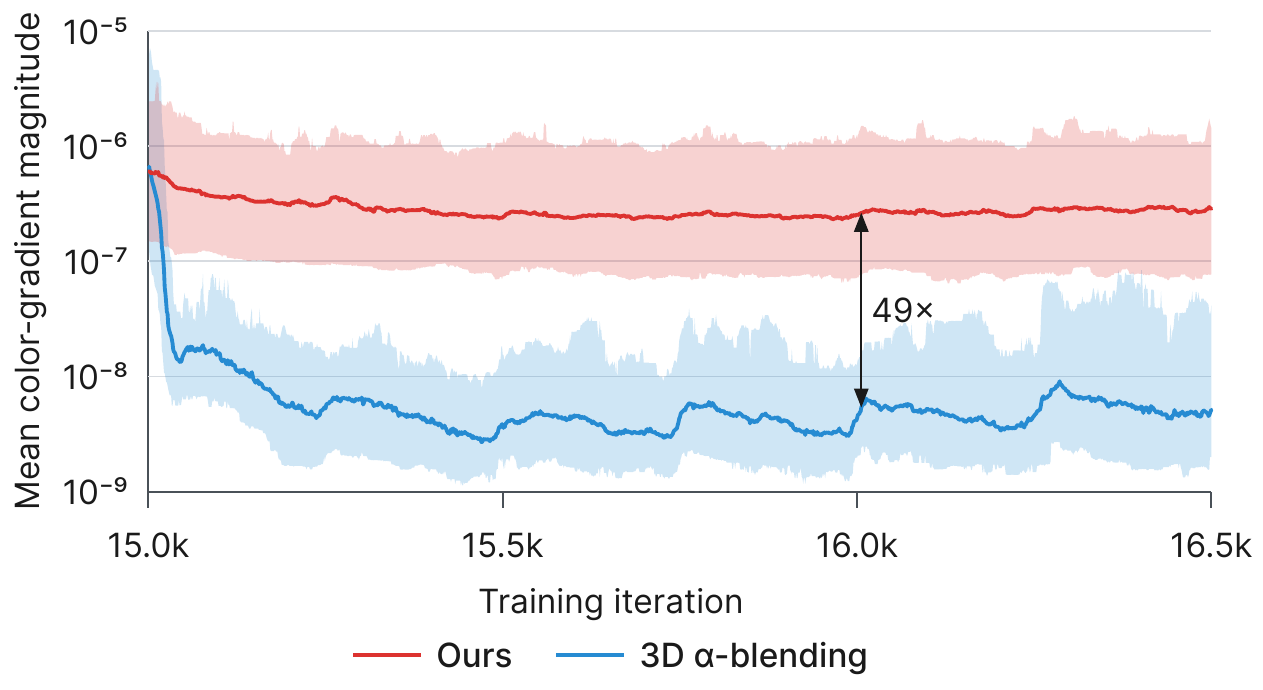}
  \caption{\textbf{Layer composition.} Mean $\|\partial\mathcal{L}/\partial\mathbf{c}\|_2$ over the
  rendered Gaussians of Layer~1, shown as the geometric mean (line) and full range (band) across
  the Mip-NeRF360 scenes. Averaged over 15.5k--16.5k, the gradient under 3D $\alpha$-blending is
  49$\times$ weaker than under our image-space compositing.}
  \label{fig:grad}
\end{figure}
\paragraph{Layer composition}
We compare our image-space compositing with rendering all Gaussians jointly in a single 3D $\alpha$-blending pass. In that pass, the upper-layer Gaussians are occluded by the dense base layer or driven toward zero opacity, which weakens their gradients.
\Cref{fig:grad} tracks the loss gradient $\|\partial\mathcal{L}/\partial\mathbf{c}\|_2$ reaching Layer~1's Gaussians over iterations 15k--16.5k. With 3D $\alpha$-blending, it quickly falls to 1/49 of its value under image-space compositing, and most of these Gaussians are pruned, so Layer~1 contributes little. Image-space compositing avoids this occlusion and yields higher PSNR (30.80 vs.\ 30.12).

\paragraph{Color parameterization}
We compare our MLP-decoded colors with the SH parameterization used in 3DGS (SH color). To ensure a fair comparison, we zero-center the SH outputs so that this variant can also produce negative colors. Our MLP parameterization achieves higher PSNR (30.80 vs.\ 30.42), suggesting that an MLP is better suited for modeling residual corrections.

\begin{figure}[t]
  \centering
  \includegraphics[width=\columnwidth]{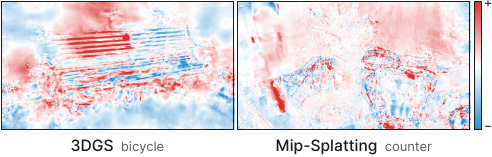}
  \caption{\textbf{Color range.} $\text{Layer~1} \times 20$ for two views in
  \cref{fig:qualitative_results}, shown with its sign. Red is a positive
  correction and blue a negative one.}
  \label{fig:signed}
\end{figure}

\paragraph{Color range}
We compare three ranges for Layer~1's color output. A standard sigmoid gives $(0,1)$, $\tanh$ gives $(-1,1)$, and our zero-centered sigmoid gives $(-0.5, 0.5)$.
Since the base layer already captures the overall structure, the residual left for Layer~1 is small and takes both signs (\cref{fig:signed}). The standard sigmoid cannot produce negative colors, so Layer~1 is optimized to transparency and mostly pruned, and PSNR drops to 30.14. The $\tanh$ variant covers both signs, but its range is much wider than the residual requires (30.61). The zero-centered sigmoid is both signed and tightly bounded (30.80).

\paragraph{Initialization}
We compare our error-driven initialization with standard SfM-point initialization. SfM points are effective for initializing the base layer but carry no information about the residual left by the preceding layers.
At a matched anchor count, one per selected Gaussian and equal to the number of SfM points, error-driven placement improves PSNR (30.64 vs.\ 30.54). Sampling more anchors in the indoor scenes (\cref{sec:implementation}) lifts it to 30.80.

\paragraph{Base learning rate}
We vary the base layer's learning rate after Layer~1 is added. At LR $\times 0$ the base layer stops at 15k and can no longer be refined, and PSNR drops to 30.43. At LR $\times 1$ the residual left for Layer~1 is less stable (30.59). A reduced rate gives both refinement and stability (30.80).

\section{Conclusion}

We presented Painter's GS, a progressive multi-layer framework that reconstructs a Gaussian splatting scene from coarse structure to fine details. Each layer is a separate set of Gaussians, and the upper layers learn the residual errors left by the preceding layers, from view-dependent appearance and fine details to global shifts in brightness and color. Because every layer is rendered in its own pass and composited in image space, the preceding layers cannot occlude the upper layer or weaken its gradient.

On every backbone and dataset we tested, a single added layer improves quality without additional training iterations. Painter's GS sets a new state of the art on all three datasets, while the added layer costs only about 1 to 2\,ms per frame and tens of megabytes of storage. The first upper layer recovers most of the residual, and further layers bring progressively smaller gains, so we use two layers by default.

{\fussy One limitation is that the layers are composited without a joint depth ordering, so an upper layer corrects the appearance of the base layer but not its geometry. Nevertheless, our framework consistently improves diverse backbones and applies to any Gaussian splatting method. More broadly, we hope that progressive layered refinement becomes a common strategy for improving Gaussian splatting.\par}
\section*{LLM Usage Statement}
We used Claude Code and Codex for writing assistance, literature search, coding, and experiments.
We directed these tools, verified all outputs, and take full responsibility for the content of this paper.

\par %
{
    \small
    \bibliographystyle{ieeenat_fullname}
    \bibliography{main}
}

\clearpage
\appendix
\crefname{table}{Table}{Tables}
\crefname{figure}{Figure}{Figures}
\crefname{section}{Section}{Sections}
\crefname{appendix}{Section}{Sections}
\Crefname{appendix}{Section}{Sections}
\setcounter{dbltopnumber}{4}
\renewcommand{\dbltopfraction}{0.95}
\edef\ArxivSupplPage{\the\value{page}}
\let\ArxivMakeTitleSuppl\maketitlesupplementary
\def\maketitlesupplementary{\setcounter{page}{\ArxivSupplPage}\ArxivMakeTitleSuppl}

\setcounter{page}{1}
\maketitlesupplementary

\section{Additional Implementation Details}
\label{sec:suppl_impl}

\paragraph{Training schedule}
Section~5.1.3 of the paper describes the standard schedule, which trains for
30k iterations and adds Layer~1 at 15k. SSS~\cite{Zhu2025StudentSplatting} and
AuGS~\cite{Yang2026AuGS} train on their own schedules, and we keep them, so
that each result in Table~1 of the paper still uses the same number of
iterations as its baseline.

SSS trains for 20k iterations on stump, 30k on bicycle, drjohnson, and
playroom, and 40k on the other seven scenes. We add Layer~1 at 15k in the
scenes trained for 20k or 30k iterations, and at 20k in the scenes trained
for 40k.

AuGS trains in three stages. It first reconstructs the scene, then augments it
with new Gaussians that are optimized in image space and projected into 3D, and
finally optimizes the two sets jointly. We add Layer~1 at the start of this
joint stage. Since the base layer is itself still being optimized at this
point, we scale its learning rates by 0.4 in the Mip-NeRF360 outdoor scenes
and by 0.7 in the other scenes, instead of 0.1 and 0.2.

\paragraph{Regularization of the base layer}
The joint stage minimizes the loss $\mathcal{L}$ of Equation~9 of the paper,
which compares the composite rendering with the ground truth and penalizes
large Gaussians in the upper layer. Depending on the backbone, the base layer
has additional regularization terms, which we keep and add to $\mathcal{L}$.

3DGS-MCMC~\cite{Kheradmand2024GSasMCMC}, SSS~\cite{Zhu2025StudentSplatting},
and DBS~\cite{Liu2025DBS} share one pair of penalties, on the opacity and on
the scale of each primitive, so we minimize
\begin{equation}
\label{eq:suppl_reg}
\mathcal{L}
+
\lambda_{o}\sum_{i}\lvert o_{i}\rvert
+
\lambda_{\Sigma}\sum_{i}\sum_{j}
\bigl\lvert\sqrt{\operatorname{eig}_{j}(\boldsymbol{\Sigma}_{i})}\bigr\rvert ,
\end{equation}
where $\operatorname{eig}_{j}(\boldsymbol{\Sigma}_{i})$ is the $j$-th
eigenvalue of the covariance of the $i$-th primitive, and
$\lambda_{o} = \lambda_{\Sigma} = 0.01$. These penalties keep unneeded
primitives small and transparent, so that the relocation step of these methods
can move them elsewhere.

IBGS~\cite{Nguyen2025IBGS} instead supervises the geometry of its primitives,
with a multi-view photometric loss and a normal consistency loss, so we
minimize
\begin{equation}
\label{eq:suppl_ibgs}
\mathcal{L}
+
\lambda_{1}\mathcal{L}_{\mathrm{photo}} + \lambda_{2}\mathcal{L}_{\mathrm{normal}},
\end{equation}
with $\lambda_{1} = 0.3$ and $\lambda_{2} = 0.03$.

\section{Per-Scene Quantitative Results}
\label{sec:suppl_per_scene}

\cref{tab:suppl_psnr,tab:suppl_ssim,tab:suppl_lpips} present the quantitative
comparison of Table~1 of the paper per scene.

\begin{table*}[t]
  \centering
  \caption{\textbf{Per-scene PSNR$\uparrow$.}}
  \label{tab:suppl_psnr}

  \scriptsize

  \def\psnrbody{%
  \SceneWidths
  \begin{tabular}{l *{7}{w{c}{\ColMN}} *{2}{w{c}{\ColTT}} *{2}{w{c}{\ColDB}}}
  \toprule
  \textbf{Dataset}
  & \multicolumn{7}{c}{\textbf{Mip-NeRF360}}
  & \multicolumn{2}{c}{\textbf{Tanks\&Temples}}
  & \multicolumn{2}{c}{\textbf{Deep Blending}} \\
  \cmidrule(lr){2-8} \cmidrule(lr){9-10} \cmidrule(lr){11-12}
  \textbf{Method}
  & bicycle & garden & stump & room & counter & kitchen & bonsai
  & truck & train & drjohnson & playroom \\
  \midrule
  3DGS~\cite{Kerbl2023GaussianSplatting} & 25.69 & 27.82 & 26.94 & 31.90 & 29.18 & 31.63 & 32.48 & 25.45 & 22.34 & 29.42 & 30.11 \\
  \rowcolor{black!8}\quad + \textbf{Painter's GS} & 25.80 & 28.22 & 27.12 & 32.40 & 30.39 & 32.48 & 33.87 & 25.99 & 22.35 & 29.52 & 30.36 \\
  Scaffold-GS~\cite{Lu2024ScaffoldGS} & 25.69 & 27.86 & 26.90 & 32.29 & 29.68 & 31.79 & 32.83 & 25.85 & 22.50 & 29.75 & 30.90 \\
  \rowcolor{black!8}\quad + \textbf{Painter's GS} & 25.78 & 28.13 & 27.00 & 33.02 & 30.57 & 32.65 & 34.17 & 26.46 & 23.48 & 29.95 & 31.10 \\
  Mip-Splatting~\cite{Yu2024MipSplatting} & 25.94 & 28.00 & 27.16 & 32.00 & 29.33 & 31.92 & 32.71 & 25.65 & 21.86 & 28.90 & 29.90 \\
  \rowcolor{black!8}\quad + \textbf{Painter's GS} & 26.25 & 28.10 & 27.41 & 32.25 & 30.44 & 32.76 & 33.84 & 26.17 & 22.25 & 28.84 & 30.15 \\
  IBGS~\cite{Nguyen2025IBGS} & 26.10 & 27.66 & 27.33 & 32.59 & 30.70 & 32.02 & 34.99 & 25.90 & 23.73 & 29.70 & 30.25 \\
  \rowcolor{black!8}\quad + \textbf{Painter's GS} & 26.19 & 27.95 & 27.52 & 32.69 & 30.80 & 32.58 & 34.98 & 26.27 & 23.80 & 29.93 & 30.47 \\
  SSS~\cite{Zhu2025StudentSplatting} & 25.76 & 28.10 & 27.23 & 32.54 & 29.88 & 32.37 & 33.55 & 26.39 & 23.18 & 29.77 & 30.55 \\
  \rowcolor{black!8}\quad + \textbf{Painter's GS} & 26.04 & 28.41 & 27.48 & 32.99 & 30.73 & 32.96 & 34.29 & 26.71 & 23.77 & 29.99 & 30.99 \\
  3DGS-MCMC~\cite{Kheradmand2024GSasMCMC} & 26.15 & 28.19 & 27.70 & 32.44 & 29.49 & 32.22 & 32.78 & 26.44 & 22.77 & 29.53 & 30.26 \\
  \rowcolor{black!8}\quad + \textbf{Painter's GS} & 26.50 & 28.43 & 28.04 & 33.18 & 30.63 & 32.96 & 34.02 & 26.93 & 23.54 & 29.77 & 30.80 \\
  DBS (30k)~\cite{Liu2025DBS} & 25.73 & 28.04 & 27.18 & 32.78 & 30.33 & 32.42 & 33.83 & 26.42 & 22.89 & 29.33 & 30.23 \\
  \rowcolor{black!8}\quad + \textbf{Painter's GS} & 26.30 & 28.44 & 27.48 & 33.51 & 30.94 & 33.01 & 34.58 & 26.91 & 23.80 & 29.63 & 30.92 \\
  AuGS~\cite{Yang2026AuGS} & 26.34 & 28.37 & 27.79 & 33.32 & 30.85 & 33.02 & 34.74 & 26.85 & 23.42 & 29.75 & 30.47 \\
  \rowcolor{black!8}\quad + \textbf{Painter's GS} & 26.38 & 28.33 & 27.83 & 33.54 & 30.98 & 33.17 & 35.04 & 27.04 & 23.75 & 29.82 & 30.53 \\
  ResGS~\cite{Lyu2025ResGS} & 26.10 & 28.29 & 27.53 & 32.82 & 29.60 & 32.52 & 32.96 & 26.15 & 22.41 & 29.48 & 30.22 \\
  \rowcolor{black!8}\quad + \textbf{Painter's GS} & 26.54 & 28.71 & 28.11 & 33.52 & 30.87 & 33.38 & 34.44 & 26.82 & 23.31 & 30.21 & 30.89 \\
  \CBottomrule
  \end{tabular}%
  }%
  \setlength{\tabcolsep}{0pt}\sbox0{\psnrbody}%
  \setlength{\tabcolsep}{\dimexpr(\textwidth-\wd0)/24\relax}%
  \psnrbody
\end{table*}

\begin{table*}[t]
  \centering
  \caption{\textbf{Per-scene SSIM$\uparrow$.}}
  \label{tab:suppl_ssim}

  \scriptsize

  \def\ssimbody{%
  \SceneWidths
  \begin{tabular}{l *{7}{w{c}{\ColMN}} *{2}{w{c}{\ColTT}} *{2}{w{c}{\ColDB}}}
  \toprule
  \textbf{Dataset}
  & \multicolumn{7}{c}{\textbf{Mip-NeRF360}}
  & \multicolumn{2}{c}{\textbf{Tanks\&Temples}}
  & \multicolumn{2}{c}{\textbf{Deep Blending}} \\
  \cmidrule(lr){2-8} \cmidrule(lr){9-10} \cmidrule(lr){11-12}
  \textbf{Method}
  & bicycle & garden & stump & room & counter & kitchen & bonsai
  & truck & train & drjohnson & playroom \\
  \midrule
  3DGS~\cite{Kerbl2023GaussianSplatting} & 0.779 & 0.874 & 0.783 & 0.928 & 0.915 & 0.933 & 0.947 & 0.881 & 0.821 & 0.903 & 0.902 \\
  \rowcolor{black!8}\quad + \textbf{Painter's GS} & 0.779 & 0.875 & 0.785 & 0.935 & 0.925 & 0.938 & 0.954 & 0.886 & 0.819 & 0.904 & 0.906 \\
  Scaffold-GS~\cite{Lu2024ScaffoldGS} & 0.774 & 0.869 & 0.778 & 0.931 & 0.918 & 0.932 & 0.949 & 0.882 & 0.821 & 0.904 & 0.907 \\
  \rowcolor{black!8}\quad + \textbf{Painter's GS} & 0.773 & 0.873 & 0.779 & 0.936 & 0.926 & 0.939 & 0.956 & 0.890 & 0.833 & 0.906 & 0.908 \\
  Mip-Splatting~\cite{Yu2024MipSplatting} & 0.803 & 0.883 & 0.801 & 0.933 & 0.920 & 0.936 & 0.951 & 0.889 & 0.824 & 0.896 & 0.901 \\
  \rowcolor{black!8}\quad + \textbf{Painter's GS} & 0.806 & 0.882 & 0.805 & 0.935 & 0.925 & 0.939 & 0.955 & 0.892 & 0.825 & 0.898 & 0.904 \\
  IBGS~\cite{Nguyen2025IBGS} & 0.805 & 0.867 & 0.810 & 0.933 & 0.926 & 0.928 & 0.957 & 0.889 & 0.844 & 0.907 & 0.907 \\
  \rowcolor{black!8}\quad + \textbf{Painter's GS} & 0.803 & 0.872 & 0.807 & 0.935 & 0.929 & 0.938 & 0.958 & 0.890 & 0.839 & 0.908 & 0.909 \\
  SSS~\cite{Zhu2025StudentSplatting} & 0.798 & 0.882 & 0.813 & 0.938 & 0.925 & 0.939 & 0.955 & 0.893 & 0.844 & 0.905 & 0.908 \\
  \rowcolor{black!8}\quad + \textbf{Painter's GS} & 0.801 & 0.885 & 0.816 & 0.940 & 0.927 & 0.940 & 0.957 & 0.895 & 0.847 & 0.904 & 0.911 \\
  3DGS-MCMC~\cite{Kheradmand2024GSasMCMC} & 0.812 & 0.885 & 0.822 & 0.937 & 0.923 & 0.939 & 0.953 & 0.897 & 0.841 & 0.901 & 0.910 \\
  \rowcolor{black!8}\quad + \textbf{Painter's GS} & 0.812 & 0.886 & 0.828 & 0.940 & 0.927 & 0.941 & 0.956 & 0.900 & 0.840 & 0.904 & 0.912 \\
  DBS (30k)~\cite{Liu2025DBS} & 0.798 & 0.879 & 0.809 & 0.940 & 0.928 & 0.937 & 0.957 & 0.895 & 0.836 & 0.907 & 0.909 \\
  \rowcolor{black!8}\quad + \textbf{Painter's GS} & 0.808 & 0.885 & 0.813 & 0.942 & 0.930 & 0.940 & 0.958 & 0.900 & 0.841 & 0.907 & 0.912 \\
  AuGS~\cite{Yang2026AuGS} & 0.814 & 0.887 & 0.825 & 0.941 & 0.929 & 0.940 & 0.957 & 0.899 & 0.846 & 0.903 & 0.911 \\
  \rowcolor{black!8}\quad + \textbf{Painter's GS} & 0.815 & 0.887 & 0.824 & 0.942 & 0.930 & 0.942 & 0.959 & 0.900 & 0.846 & 0.903 & 0.911 \\
  ResGS~\cite{Lyu2025ResGS} & 0.811 & 0.887 & 0.817 & 0.939 & 0.926 & 0.941 & 0.955 & 0.893 & 0.840 & 0.900 & 0.903 \\
  \rowcolor{black!8}\quad + \textbf{Painter's GS} & 0.822 & 0.890 & 0.828 & 0.944 & 0.931 & 0.943 & 0.959 & 0.899 & 0.848 & 0.911 & 0.912 \\
  \CBottomrule
  \end{tabular}%
  }%
  \setlength{\tabcolsep}{0pt}\sbox0{\ssimbody}%
  \setlength{\tabcolsep}{\dimexpr(\textwidth-\wd0)/24\relax}%
  \ssimbody
\end{table*}

\begin{table*}[t]
  \centering
  \caption{\textbf{Per-scene LPIPS$\downarrow$.}}
  \label{tab:suppl_lpips}

  \scriptsize

  \def\lpipsbody{%
  \SceneWidths
  \begin{tabular}{l *{7}{w{c}{\ColMN}} *{2}{w{c}{\ColTT}} *{2}{w{c}{\ColDB}}}
  \toprule
  \textbf{Dataset}
  & \multicolumn{7}{c}{\textbf{Mip-NeRF360}}
  & \multicolumn{2}{c}{\textbf{Tanks\&Temples}}
  & \multicolumn{2}{c}{\textbf{Deep Blending}} \\
  \cmidrule(lr){2-8} \cmidrule(lr){9-10} \cmidrule(lr){11-12}
  \textbf{Method}
  & bicycle & garden & stump & room & counter & kitchen & bonsai
  & truck & train & drjohnson & playroom \\
  \midrule
  3DGS~\cite{Kerbl2023GaussianSplatting} & 0.202 & 0.103 & 0.208 & 0.191 & 0.178 & 0.113 & 0.173 & 0.144 & 0.196 & 0.239 & 0.243 \\
  \rowcolor{black!8}\quad + \textbf{Painter's GS} & 0.211 & 0.102 & 0.209 & 0.171 & 0.155 & 0.104 & 0.150 & 0.125 & 0.200 & 0.236 & 0.241 \\
  Scaffold-GS~\cite{Lu2024ScaffoldGS} & 0.222 & 0.112 & 0.227 & 0.183 & 0.178 & 0.115 & 0.173 & 0.143 & 0.205 & 0.256 & 0.254 \\
  \rowcolor{black!8}\quad + \textbf{Painter's GS} & 0.225 & 0.103 & 0.227 & 0.171 & 0.153 & 0.102 & 0.148 & 0.122 & 0.192 & 0.249 & 0.249 \\
  Mip-Splatting~\cite{Yu2024MipSplatting} & 0.163 & 0.089 & 0.182 & 0.174 & 0.167 & 0.107 & 0.157 & 0.124 & 0.190 & 0.246 & 0.236 \\
  \rowcolor{black!8}\quad + \textbf{Painter's GS} & 0.169 & 0.091 & 0.183 & 0.170 & 0.152 & 0.102 & 0.146 & 0.115 & 0.194 & 0.246 & 0.238 \\
  IBGS~\cite{Nguyen2025IBGS} & 0.173 & 0.119 & 0.184 & 0.177 & 0.153 & 0.114 & 0.152 & 0.122 & 0.174 & 0.237 & 0.242 \\
  \rowcolor{black!8}\quad + \textbf{Painter's GS} & 0.184 & 0.107 & 0.189 & 0.171 & 0.150 & 0.104 & 0.144 & 0.121 & 0.179 & 0.236 & 0.241 \\
  SSS~\cite{Zhu2025StudentSplatting} & 0.173 & 0.091 & 0.174 & 0.168 & 0.156 & 0.104 & 0.152 & 0.111 & 0.170 & 0.248 & 0.244 \\
  \rowcolor{black!8}\quad + \textbf{Painter's GS} & 0.180 & 0.090 & 0.174 & 0.163 & 0.150 & 0.100 & 0.148 & 0.110 & 0.170 & 0.251 & 0.244 \\
  3DGS-MCMC~\cite{Kheradmand2024GSasMCMC} & 0.161 & 0.089 & 0.164 & 0.172 & 0.164 & 0.108 & 0.161 & 0.110 & 0.182 & 0.237 & 0.240 \\
  \rowcolor{black!8}\quad + \textbf{Painter's GS} & 0.171 & 0.089 & 0.164 & 0.165 & 0.153 & 0.101 & 0.147 & 0.107 & 0.185 & 0.236 & 0.239 \\
  DBS (30k)~\cite{Liu2025DBS} & 0.166 & 0.095 & 0.176 & 0.164 & 0.152 & 0.109 & 0.151 & 0.108 & 0.181 & 0.236 & 0.234 \\
  \rowcolor{black!8}\quad + \textbf{Painter's GS} & 0.165 & 0.090 & 0.173 & 0.159 & 0.146 & 0.105 & 0.144 & 0.107 & 0.180 & 0.236 & 0.233 \\
  AuGS~\cite{Yang2026AuGS} & 0.157 & 0.086 & 0.160 & 0.166 & 0.156 & 0.105 & 0.155 & 0.108 & 0.177 & 0.231 & 0.232 \\
  \rowcolor{black!8}\quad + \textbf{Painter's GS} & 0.157 & 0.086 & 0.160 & 0.160 & 0.146 & 0.099 & 0.143 & 0.100 & 0.174 & 0.230 & 0.231 \\
  ResGS~\cite{Lyu2025ResGS} & 0.149 & 0.083 & 0.164 & 0.159 & 0.150 & 0.099 & 0.147 & 0.106 & 0.159 & 0.231 & 0.224 \\
  \rowcolor{black!8}\quad + \textbf{Painter's GS} & 0.150 & 0.083 & 0.161 & 0.155 & 0.143 & 0.097 & 0.142 & 0.101 & 0.159 & 0.221 & 0.217 \\
  \CBottomrule
  \end{tabular}%
  }%
  \setlength{\tabcolsep}{0pt}\sbox0{\lpipsbody}%
  \setlength{\tabcolsep}{\dimexpr(\textwidth-\wd0)/24\relax}%
  \lpipsbody
\end{table*}

\section{More Qualitative Results}
\label{sec:suppl_qualitative}

\begin{figure*}[p]
  \centering
  \includegraphics[width=\textwidth]{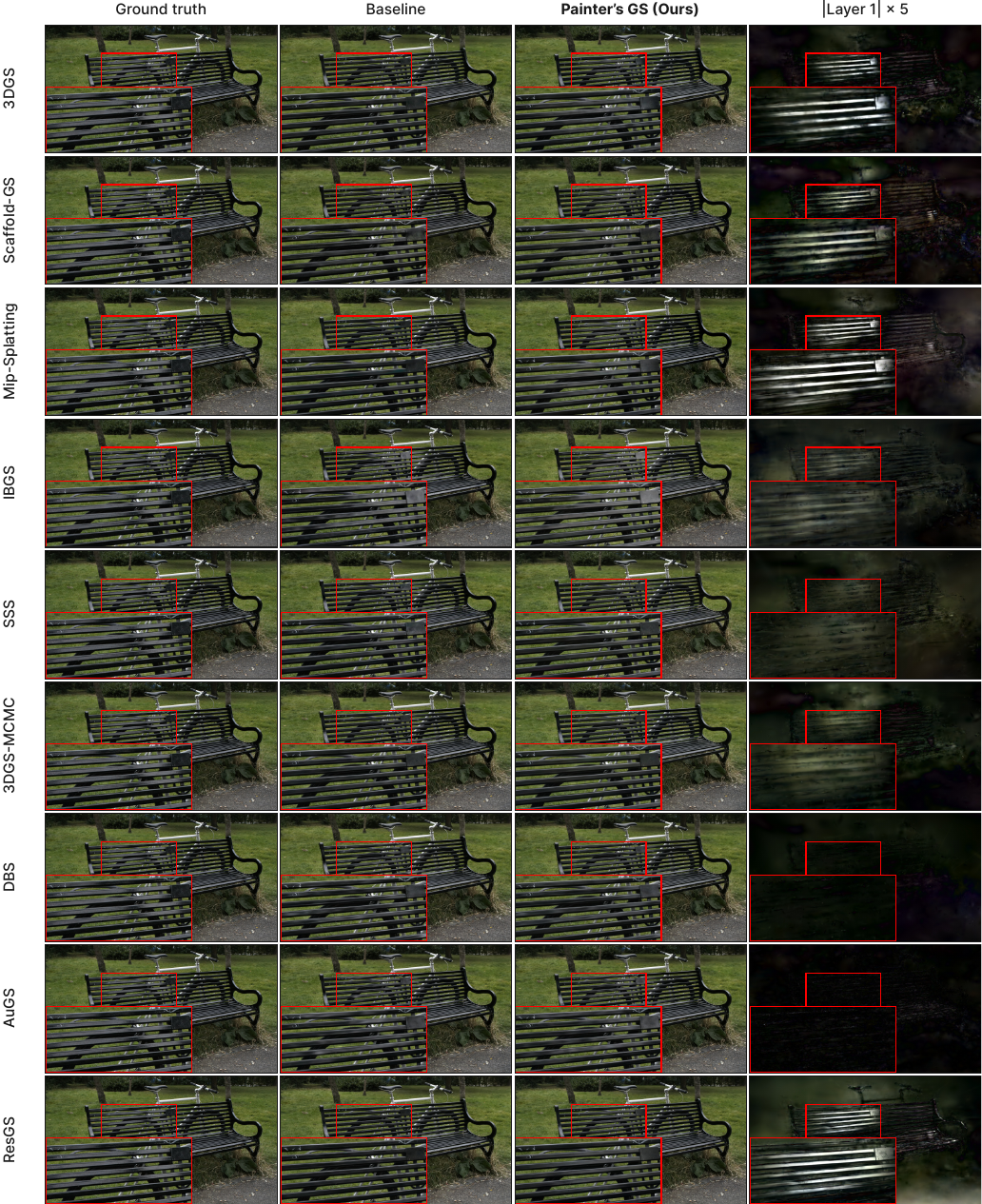}
  \caption{\textbf{Qualitative results on Mip-NeRF360 (bicycle).}}
  \label{fig:suppl_qual_bicycle}
\end{figure*}

\begin{figure*}[p]
  \centering
  \includegraphics[width=\textwidth]{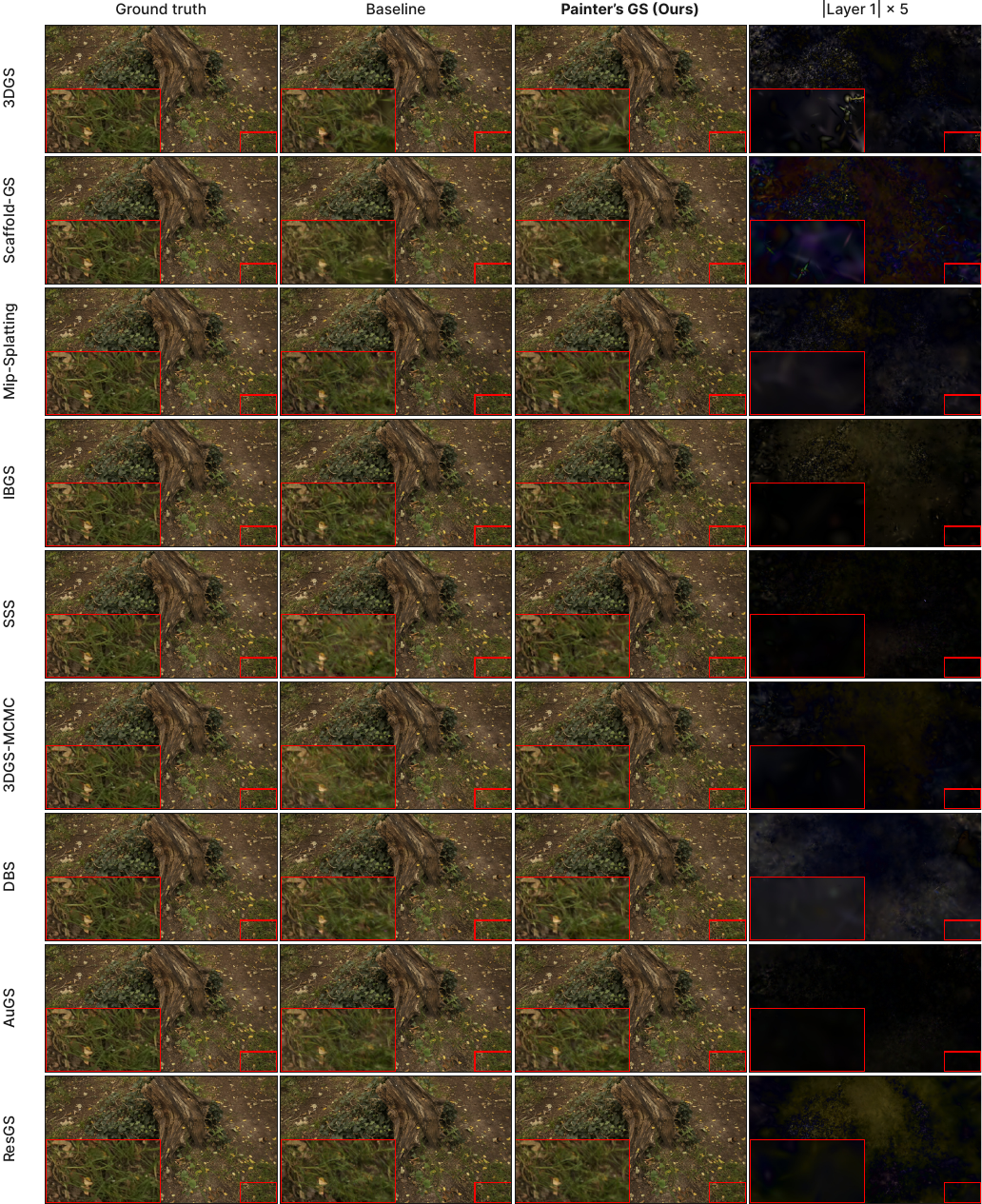}
  \caption{\textbf{Qualitative results on Mip-NeRF360 (stump).}}
  \label{fig:suppl_qual_stump}
\end{figure*}

\begin{figure*}[p]
  \centering
  \includegraphics[width=\textwidth]{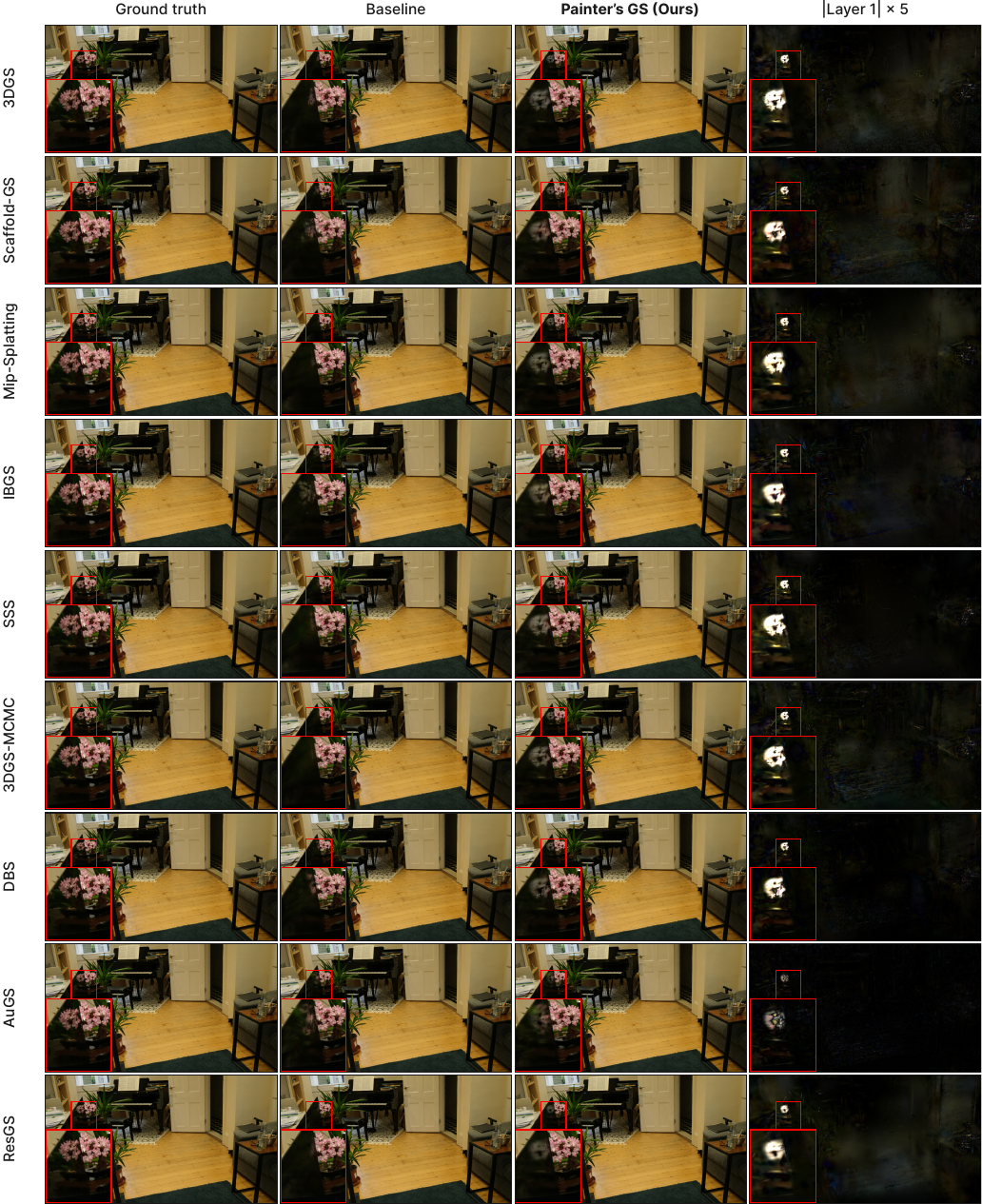}
  \caption{\textbf{Qualitative results on Mip-NeRF360 (room).}}
  \label{fig:suppl_qual_room}
\end{figure*}

\begin{figure*}[p]
  \centering
  \includegraphics[width=\textwidth]{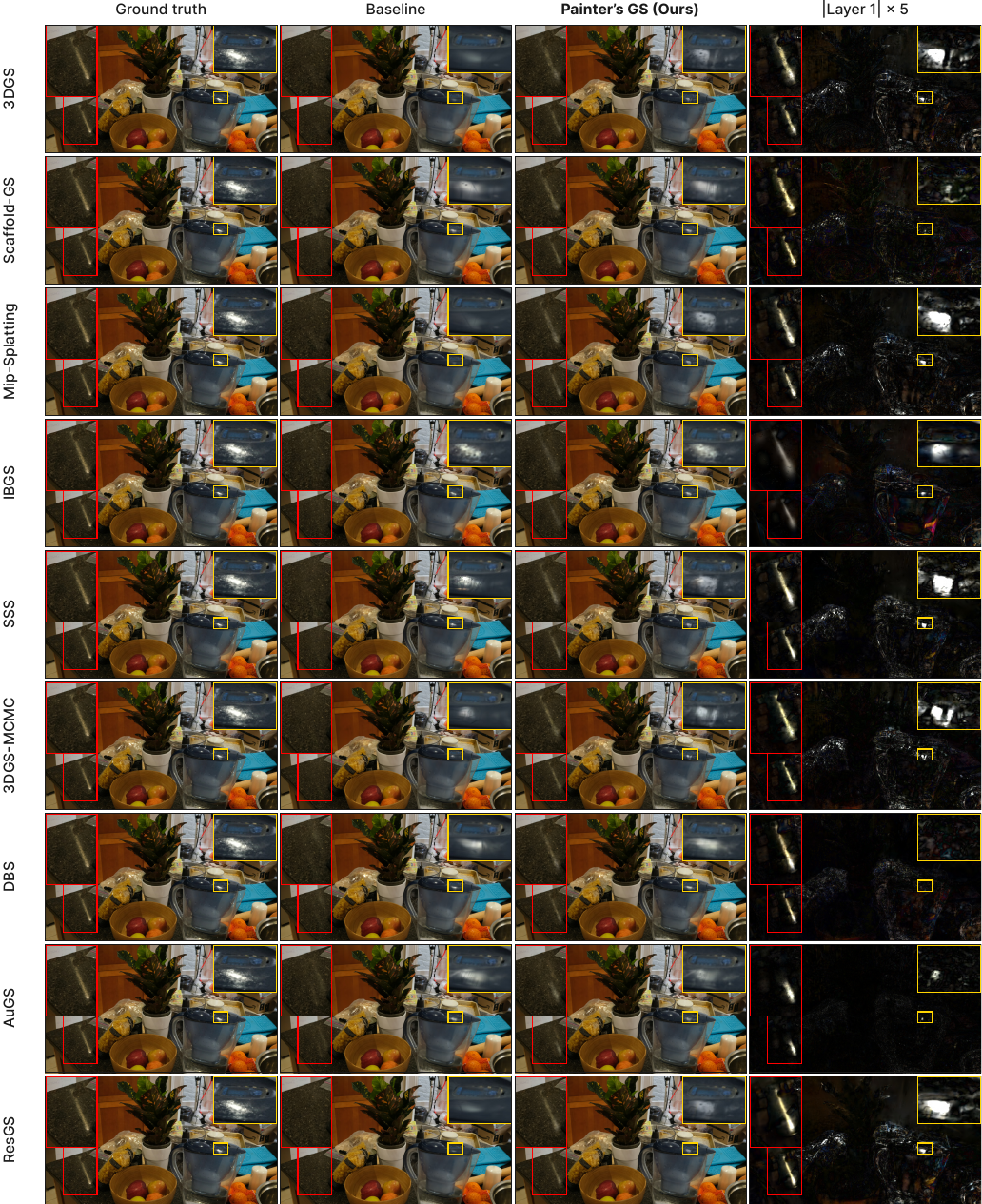}
  \caption{\textbf{Qualitative results on Mip-NeRF360 (counter).}}
  \label{fig:suppl_qual_counter}
\end{figure*}

\begin{figure*}[p]
  \centering
  \includegraphics[width=\textwidth]{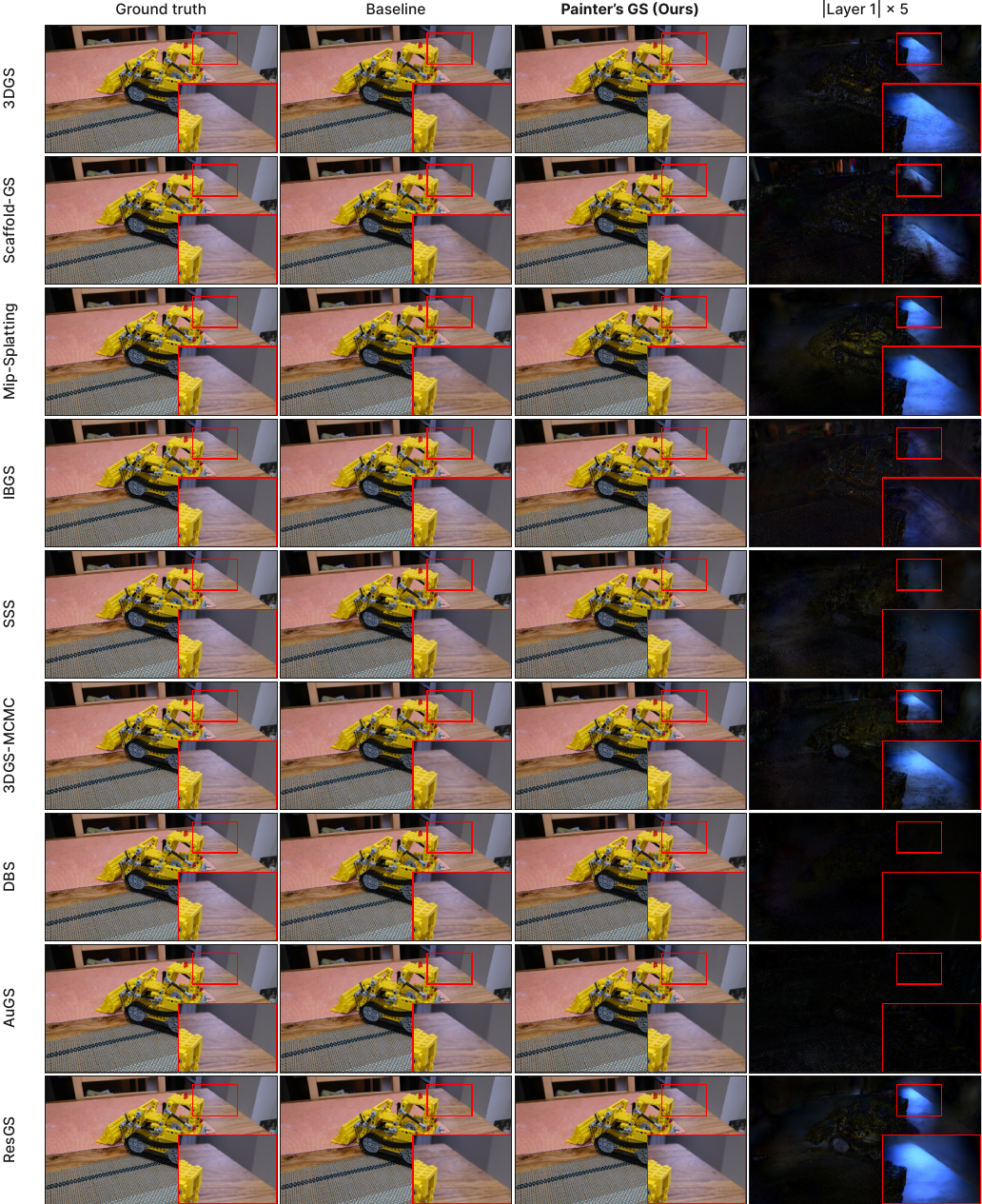}
  \caption{\textbf{Qualitative results on Mip-NeRF360 (kitchen).}}
  \label{fig:suppl_qual_kitchen}
\end{figure*}

\begin{figure*}[p]
  \centering
  \includegraphics[width=\textwidth]{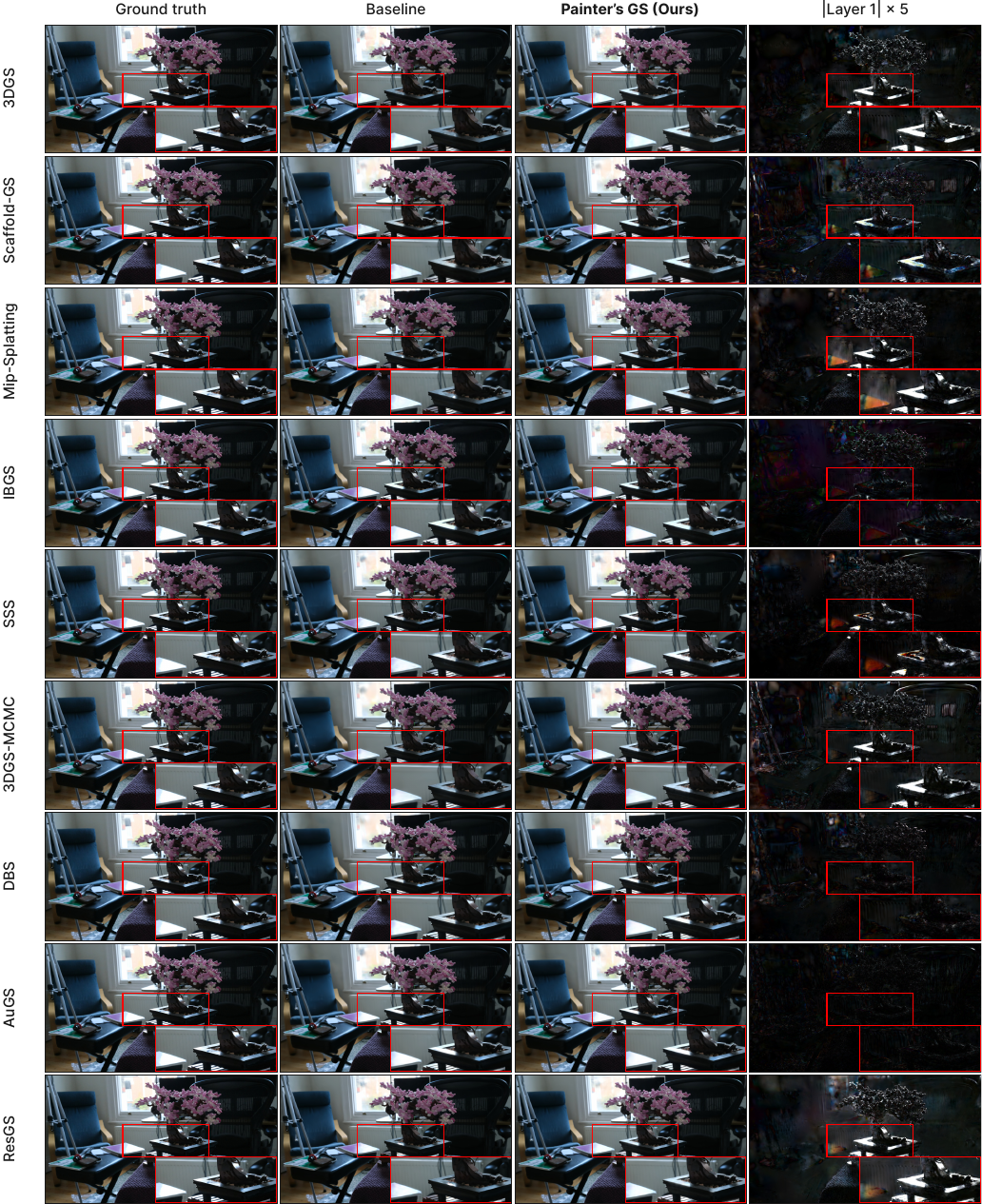}
  \caption{\textbf{Qualitative results on Mip-NeRF360 (bonsai).}}
  \label{fig:suppl_qual_bonsai}
\end{figure*}

\begin{figure*}[p]
  \centering
  \includegraphics[width=\textwidth]{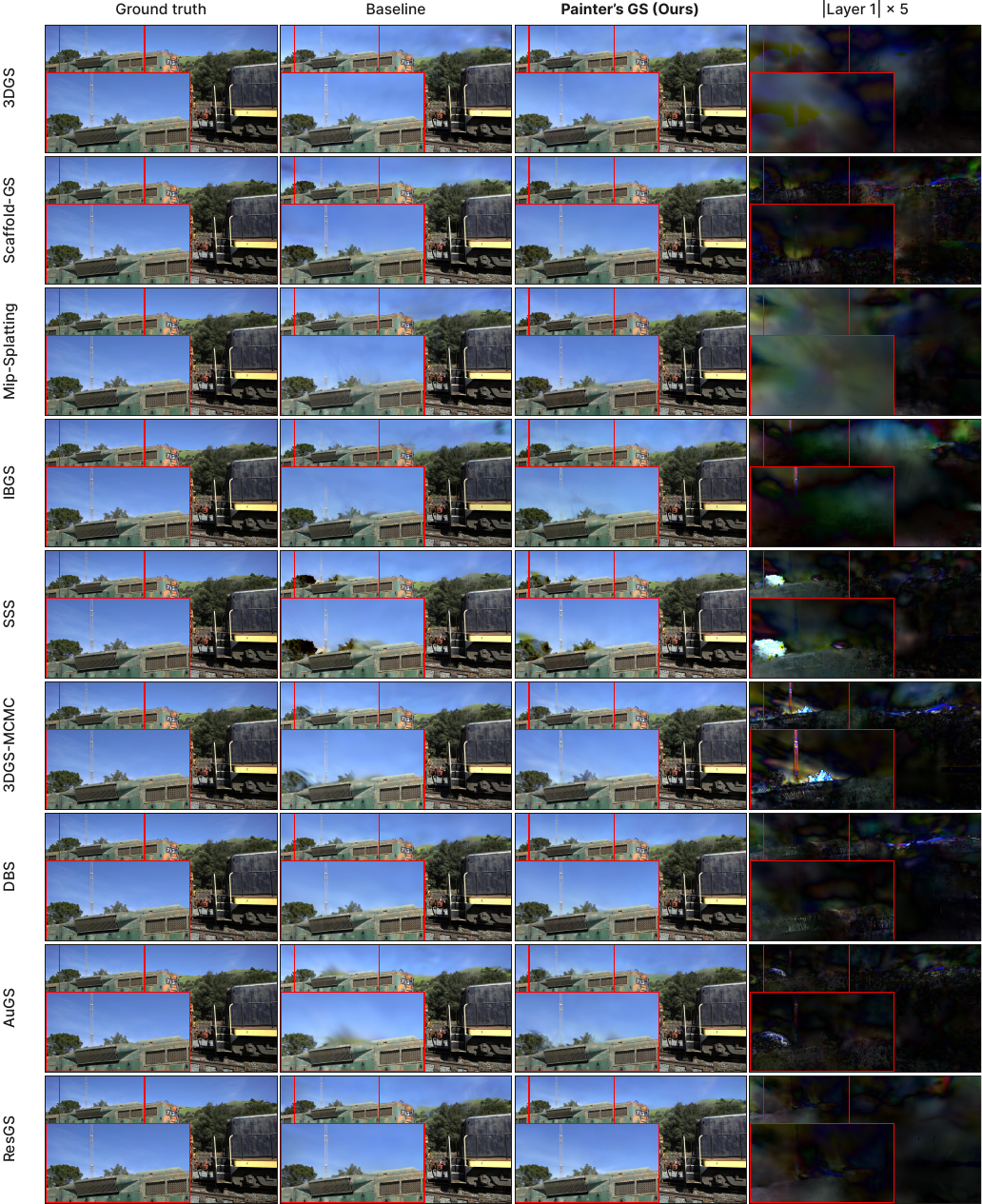}
  \caption{\textbf{Qualitative results on Tanks\&Temples (train).}}
  \label{fig:suppl_qual_train}
\end{figure*}

\begin{figure*}[p]
  \centering
  \includegraphics[width=\textwidth]{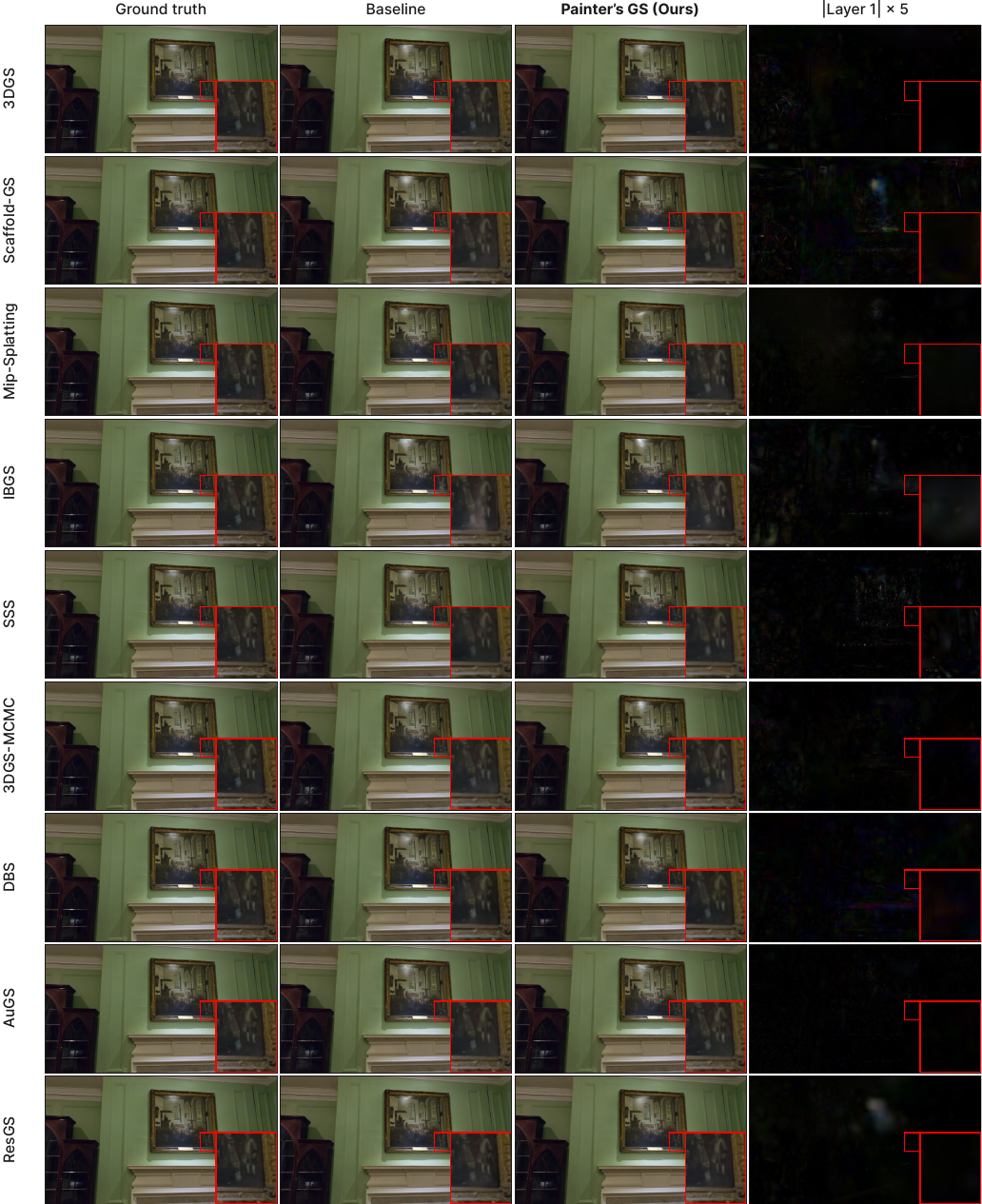}
  \caption{\textbf{Qualitative results on Deep Blending (drjohnson).}}
  \label{fig:suppl_qual_drjohnson}
\end{figure*}

\begin{figure*}[p]
  \centering
  \includegraphics[width=\textwidth]{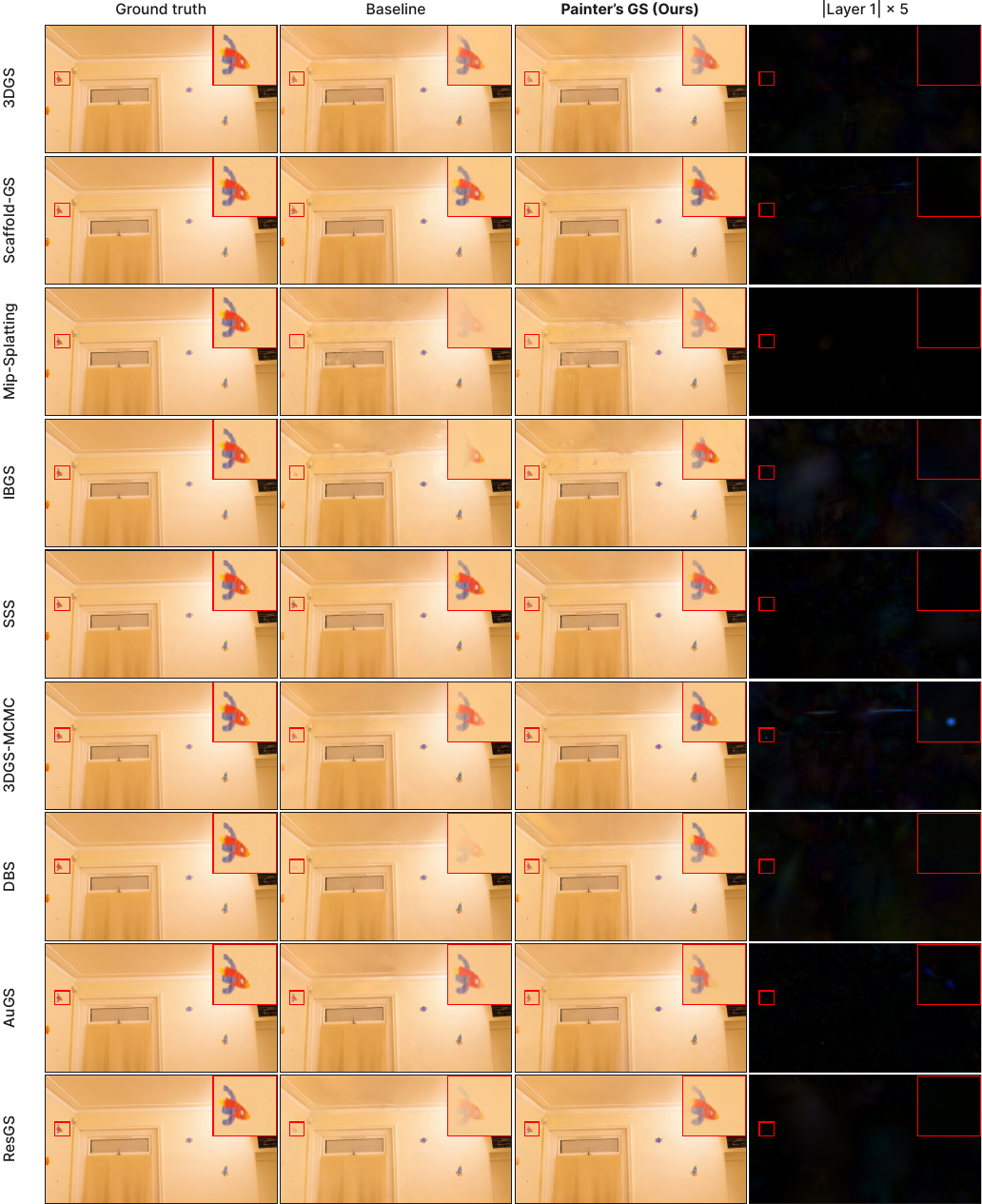}
  \caption{\textbf{Qualitative results on Deep Blending (playroom).}}
  \label{fig:suppl_qual_playroom}
\end{figure*}

\crefrange{fig:suppl_qual_bicycle}{fig:suppl_qual_playroom} present the
qualitative comparison of Figure~4 of the paper for each of its nine scenes,
with all nine backbones in each figure. Each figure keeps the test view of Figure~4 for that
scene and marks the same region, and the rows follow the order of Table~1 of the
paper. As in Figure~4, Layer~1 is shown as $|\text{Layer~1}| \times 5$.

\section{Per-Scene Efficiency}
\label{sec:suppl_efficiency}

\cref{tab:suppl_fps_orig,tab:suppl_fps_ours,tab:suppl_storage,tab:suppl_train}
extend Table~2 of the paper from Mip-NeRF360 to all three datasets, reporting
the cost of adding an upper layer per scene.

\begin{table*}[t]
  \centering
  \caption{\textbf{Per-scene rendering speed (FPS$\uparrow$) under the original
  renderer.}}
  \label{tab:suppl_fps_orig}

  \scriptsize

  \def\fpsobody{%
  \SceneWidths
  \begin{tabular}{l *{7}{w{c}{\ColMN}} *{2}{w{c}{\ColTT}} *{2}{w{c}{\ColDB}}}
  \toprule
  \textbf{Dataset}
  & \multicolumn{7}{c}{\textbf{Mip-NeRF360}}
  & \multicolumn{2}{c}{\textbf{Tanks\&Temples}}
  & \multicolumn{2}{c}{\textbf{Deep Blending}} \\
  \cmidrule(lr){2-8} \cmidrule(lr){9-10} \cmidrule(lr){11-12}
  \textbf{Method}
  & bicycle & garden & stump & room & counter & kitchen & bonsai
  & truck & train & drjohnson & playroom \\
  \midrule
  3DGS~\cite{Kerbl2023GaussianSplatting} & \phantom{0}74.4 & \phantom{0}97.7 & 104.5 & 148.8 & 153.6 & 128.7 & 194.4 & 140.2 & 161.2 & 100.0 & 149.2 \\
  \rowcolor{black!8}\quad + \textbf{Painter's GS} & \phantom{0}62.5 & \phantom{0}79.0 & \phantom{0}90.2 & 102.3 & \phantom{0}78.7 & \phantom{0}63.9 & \phantom{0}89.7 & \phantom{0}99.4 & \phantom{0}86.4 & \phantom{0}78.0 & 119.1 \\
  Scaffold-GS~\cite{Lu2024ScaffoldGS} & 167.4 & 169.5 & 235.4 & 208.8 & 169.8 & 141.1 & 181.7 & 204.6 & 199.3 & 263.8 & 246.8 \\
  \rowcolor{black!8}\quad + \textbf{Painter's GS} & 129.5 & 128.5 & 162.3 & 158.8 & \phantom{0}89.8 & \phantom{0}70.8 & \phantom{0}92.2 & 118.8 & 110.9 & 190.1 & 200.1 \\
  Mip-Splatting~\cite{Yu2024MipSplatting} & \phantom{0}46.0 & \phantom{0}65.2 & \phantom{0}76.7 & 124.5 & 129.2 & 111.7 & 152.0 & 101.9 & 143.4 & \phantom{0}85.9 & 120.3 \\
  \rowcolor{black!8}\quad + \textbf{Painter's GS} & \phantom{0}41.7 & \phantom{0}53.4 & \phantom{0}67.4 & 100.2 & \phantom{0}76.7 & \phantom{0}63.0 & \phantom{0}81.2 & \phantom{0}71.7 & \phantom{0}80.7 & \phantom{0}73.4 & \phantom{0}92.3 \\
  IBGS~\cite{Nguyen2025IBGS} & \phantom{0}18.3 & \phantom{0}23.2 & \phantom{0}23.0 & \phantom{0}24.2 & \phantom{0}23.7 & \phantom{0}23.5 & \phantom{0}24.7 & \phantom{0}30.1 & \phantom{0}36.1 & \phantom{0}26.5 & \phantom{0}29.9 \\
  \rowcolor{black!8}\quad + \textbf{Painter's GS} & \phantom{0}17.9 & \phantom{0}21.1 & \phantom{0}23.2 & \phantom{0}22.3 & \phantom{0}23.2 & \phantom{0}20.2 & \phantom{0}22.2 & \phantom{0}30.2 & \phantom{0}32.4 & \phantom{0}23.9 & \phantom{0}27.6 \\
  SSS~\cite{Zhu2025StudentSplatting} & \phantom{0}73.5 & \phantom{0}70.5 & \phantom{0}71.1 & \phantom{0}79.3 & \phantom{0}65.7 & \phantom{0}60.8 & \phantom{0}81.9 & \phantom{0}76.4 & 114.3 & 182.4 & 180.7 \\
  \rowcolor{black!8}\quad + \textbf{Painter's GS} & \phantom{0}62.7 & \phantom{0}58.6 & \phantom{0}62.2 & \phantom{0}31.2 & \phantom{0}34.0 & \phantom{0}28.8 & \phantom{0}42.7 & \phantom{0}51.5 & \phantom{0}72.5 & 110.3 & 122.9 \\
  3DGS-MCMC~\cite{Kheradmand2024GSasMCMC} & \phantom{0}57.2 & \phantom{0}67.5 & \phantom{0}67.6 & 122.8 & 117.9 & 104.4 & 131.6 & \phantom{0}98.4 & 174.3 & 111.7 & 129.2 \\
  \rowcolor{black!8}\quad + \textbf{Painter's GS} & \phantom{0}50.6 & \phantom{0}60.0 & \phantom{0}59.6 & \phantom{0}69.2 & \phantom{0}62.5 & \phantom{0}54.6 & \phantom{0}71.1 & \phantom{0}71.4 & 101.9 & \phantom{0}90.5 & \phantom{0}81.4 \\
  DBS (30k)~\cite{Liu2025DBS} & \phantom{0}67.9 & \phantom{0}94.0 & \phantom{0}81.8 & 160.7 & 118.1 & 137.3 & 158.6 & 143.1 & 309.5 & 141.7 & 200.9 \\
  \rowcolor{black!8}\quad + \textbf{Painter's GS} & \phantom{0}58.5 & \phantom{0}78.2 & \phantom{0}70.0 & 107.5 & \phantom{0}75.7 & \phantom{0}99.0 & \phantom{0}95.1 & 116.6 & 134.2 & 103.0 & 147.1 \\
  AuGS~\cite{Yang2026AuGS} & \phantom{0}51.9 & \phantom{0}61.4 & \phantom{0}65.0 & 115.5 & 102.3 & \phantom{0}71.3 & 112.5 & \phantom{0}98.5 & 182.0 & 120.4 & 135.6 \\
  \rowcolor{black!8}\quad + \textbf{Painter's GS} & \phantom{0}47.3 & \phantom{0}52.8 & \phantom{0}60.5 & \phantom{0}89.7 & \phantom{0}63.8 & \phantom{0}44.0 & \phantom{0}67.9 & \phantom{0}73.9 & 101.4 & \phantom{0}88.8 & 107.4 \\
  ResGS~\cite{Lyu2025ResGS} & \phantom{0}86.3 & \phantom{0}96.1 & 111.3 & 126.9 & 122.7 & 117.3 & 127.2 & 170.4 & 137.6 & 112.8 & 185.0 \\
  \rowcolor{black!8}\quad + \textbf{Painter's GS} & \phantom{0}64.1 & \phantom{0}60.9 & \phantom{0}84.8 & \phantom{0}76.3 & \phantom{0}65.0 & \phantom{0}56.8 & \phantom{0}69.5 & 103.6 & \phantom{0}81.0 & \phantom{0}81.0 & 101.0 \\
  \CBottomrule
  \end{tabular}%
  }%
  \setlength{\tabcolsep}{0pt}\sbox0{\fpsobody}%
  \setlength{\tabcolsep}{\dimexpr(\textwidth-\wd0)/24\relax}%
  \fpsobody
\end{table*}

\begin{table*}[t]
  \centering
  \caption{\textbf{Per-scene rendering speed (FPS$\uparrow$) under our renderer.}}
  \label{tab:suppl_fps_ours}

  \scriptsize

  \def\fpsubody{%
  \SceneWidths
  \begin{tabular}{l *{7}{w{c}{\ColMN}} *{2}{w{c}{\ColTT}} *{2}{w{c}{\ColDB}}}
  \toprule
  \textbf{Dataset}
  & \multicolumn{7}{c}{\textbf{Mip-NeRF360}}
  & \multicolumn{2}{c}{\textbf{Tanks\&Temples}}
  & \multicolumn{2}{c}{\textbf{Deep Blending}} \\
  \cmidrule(lr){2-8} \cmidrule(lr){9-10} \cmidrule(lr){11-12}
  \textbf{Method}
  & bicycle & garden & stump & room & counter & kitchen & bonsai
  & truck & train & drjohnson & playroom \\
  \midrule
  3DGS~\cite{Kerbl2023GaussianSplatting} & 317.0 & 375.4 & 494.5 & 700.8 & 634.1 & 485.8 & 809.8 & 478.9 & 511.1 & \phantom{0}502.8 & 745.1 \\
  \rowcolor{black!8}\quad + \textbf{Painter's GS} & 280.1 & 314.7 & 450.0 & 460.6 & 239.6 & 175.1 & 247.4 & 299.9 & 226.1 & \phantom{0}436.8 & 689.1 \\
  Scaffold-GS~\cite{Lu2024ScaffoldGS} & 475.8 & 441.0 & 664.3 & 694.4 & 555.7 & 389.0 & 533.4 & 643.2 & 658.8 & 1015.5 & 977.5 \\
  \rowcolor{black!8}\quad + \textbf{Painter's GS} & 388.8 & 302.8 & 515.1 & 487.0 & 227.3 & 163.1 & 234.7 & 344.7 & 296.0 & \phantom{0}711.4 & 774.7 \\
  Mip-Splatting~\cite{Yu2024MipSplatting} & 256.0 & 295.2 & 423.3 & 606.2 & 577.3 & 428.8 & 677.0 & 440.1 & 512.4 & \phantom{0}486.8 & 629.2 \\
  \rowcolor{black!8}\quad + \textbf{Painter's GS} & 223.7 & 204.8 & 376.5 & 458.3 & 226.4 & 177.9 & 227.9 & 229.1 & 217.2 & \phantom{0}400.3 & 558.8 \\
  IBGS~\cite{Nguyen2025IBGS} & \phantom{0}32.7 & \phantom{0}37.4 & \phantom{0}39.2 & \phantom{0}34.9 & \phantom{0}34.9 & \phantom{0}32.6 & \phantom{0}33.9 & \phantom{0}50.2 & \phantom{0}55.0 & \phantom{0}\phantom{0}41.3 & \phantom{0}45.8 \\
  \rowcolor{black!8}\quad + \textbf{Painter's GS} & \phantom{0}31.9 & \phantom{0}34.9 & \phantom{0}39.9 & \phantom{0}34.2 & \phantom{0}33.3 & \phantom{0}30.3 & \phantom{0}31.2 & \phantom{0}50.4 & \phantom{0}51.1 & \phantom{0}\phantom{0}38.8 & \phantom{0}42.7 \\
  SSS~\cite{Zhu2025StudentSplatting} & 230.7 & 215.6 & 198.3 & 369.1 & 262.1 & 225.8 & 316.7 & 227.9 & 331.7 & \phantom{0}736.4 & 735.5 \\
  \rowcolor{black!8}\quad + \textbf{Painter's GS} & 216.8 & 189.8 & 183.1 & 163.5 & 126.8 & \phantom{0}98.4 & 162.7 & 147.2 & 197.2 & \phantom{0}529.5 & 544.9 \\
  3DGS-MCMC~\cite{Kheradmand2024GSasMCMC} & 182.5 & 217.6 & 187.5 & 560.0 & 449.2 & 355.6 & 452.7 & 297.2 & 522.1 & \phantom{0}508.2 & 671.0 \\
  \rowcolor{black!8}\quad + \textbf{Painter's GS} & 169.6 & 195.3 & 176.9 & 302.6 & 187.6 & 145.4 & 187.3 & 201.3 & 274.2 & \phantom{0}442.1 & 446.2 \\
  DBS (30k)~\cite{Liu2025DBS} & 141.2 & 185.5 & 166.1 & 411.5 & 293.9 & 325.6 & 342.5 & 273.8 & 547.8 & \phantom{0}325.2 & 430.6 \\
  \rowcolor{black!8}\quad + \textbf{Painter's GS} & 132.2 & 167.3 & 153.9 & 297.1 & 185.7 & 251.1 & 205.2 & 243.1 & 260.5 & \phantom{0}286.4 & 393.0 \\
  AuGS~\cite{Yang2026AuGS} & 176.4 & 204.8 & 169.3 & 466.5 & 376.5 & 312.8 & 382.3 & 275.8 & 454.7 & \phantom{0}441.7 & 522.4 \\
  \rowcolor{black!8}\quad + \textbf{Painter's GS} & 161.8 & 160.8 & 171.0 & 330.6 & 166.6 & 119.9 & 163.9 & 178.3 & 219.8 & \phantom{0}382.8 & 502.1 \\
  ResGS~\cite{Lyu2025ResGS} & 346.6 & 356.2 & 438.1 & 564.2 & 485.4 & 409.3 & 553.4 & 565.3 & 436.9 & \phantom{0}556.6 & 902.4 \\
  \rowcolor{black!8}\quad + \textbf{Painter's GS} & 254.1 & 206.3 & 352.4 & 385.8 & 224.6 & 173.5 & 264.7 & 368.5 & 226.7 & \phantom{0}464.6 & 706.8 \\
  \CBottomrule
  \end{tabular}%
  }%
  \setlength{\tabcolsep}{0pt}\sbox0{\fpsubody}%
  \setlength{\tabcolsep}{\dimexpr(\textwidth-\wd0)/24\relax}%
  \fpsubody
\end{table*}

\begin{table*}[t]
  \centering
  \caption{\textbf{Per-scene storage (MB)$\downarrow$.}}
  \label{tab:suppl_storage}

  \scriptsize

  \def\storbody{%
  \SceneWidths
  \begin{tabular}{l *{7}{w{c}{\ColMN}} *{2}{w{c}{\ColTT}} *{2}{w{c}{\ColDB}}}
  \toprule
  \textbf{Dataset}
  & \multicolumn{7}{c}{\textbf{Mip-NeRF360}}
  & \multicolumn{2}{c}{\textbf{Tanks\&Temples}}
  & \multicolumn{2}{c}{\textbf{Deep Blending}} \\
  \cmidrule(lr){2-8} \cmidrule(lr){9-10} \cmidrule(lr){11-12}
  \textbf{Method}
  & bicycle & garden & stump & room & counter & kitchen & bonsai
  & truck & train & drjohnson & playroom \\
  \midrule
  3DGS~\cite{Kerbl2023GaussianSplatting} & 1096.1 & \phantom{0}856.1 & \phantom{0}998.7 & 293.8 & 246.4 & 362.3 & 252.6 & 487.5 & 257.0 & 726.5 & 436.4 \\
  \rowcolor{black!8}\quad + \textbf{Painter's GS} & 1103.7 & \phantom{0}870.6 & \phantom{0}999.7 & 332.4 & 342.1 & 494.0 & 365.7 & 535.9 & 356.8 & 753.6 & 440.4 \\
  Scaffold-GS~\cite{Lu2024ScaffoldGS} & \phantom{0}291.6 & \phantom{0}201.6 & \phantom{0}241.1 & \phantom{0}82.4 & \phantom{0}84.0 & 101.9 & 124.8 & \phantom{0}95.5 & \phantom{0}59.3 & \phantom{0}57.6 & \phantom{0}49.0 \\
  \rowcolor{black!8}\quad + \textbf{Painter's GS} & \phantom{0}296.0 & \phantom{0}229.6 & \phantom{0}250.9 & 111.2 & 187.8 & 255.9 & 237.9 & 151.8 & 134.0 & \phantom{0}84.3 & \phantom{0}60.0 \\
  Mip-Splatting~\cite{Yu2024MipSplatting} & 1885.0 & 1350.7 & 1342.7 & 490.1 & 358.5 & 512.2 & 390.6 & 774.4 & 357.5 & 942.4 & 681.6 \\
  \rowcolor{black!8}\quad + \textbf{Painter's GS} & 1893.0 & 1386.8 & 1325.4 & 506.3 & 453.1 & 626.5 & 508.3 & 845.7 & 457.3 & 961.9 & 683.2 \\
  IBGS~\cite{Nguyen2025IBGS} & \phantom{0}600.0 & \phantom{0}394.0 & \phantom{0}459.7 & 156.0 & 123.0 & 163.4 & 144.2 & 209.9 & 101.3 & 240.5 & 173.6 \\
  \rowcolor{black!8}\quad + \textbf{Painter's GS} & \phantom{0}608.6 & \phantom{0}415.3 & \phantom{0}467.7 & 170.1 & 189.1 & 287.4 & 229.2 & 241.0 & 176.9 & 261.7 & 184.3 \\
  SSS~\cite{Zhu2025StudentSplatting} & \phantom{0}732.4 & \phantom{0}732.4 & \phantom{0}732.4 & 366.2 & 293.0 & 439.4 & 317.4 & 634.8 & 268.6 & 146.5 & 146.5 \\
  \rowcolor{black!8}\quad + \textbf{Painter's GS} & \phantom{0}737.1 & \phantom{0}741.6 & \phantom{0}741.5 & 393.0 & 367.5 & 546.5 & 377.7 & 647.5 & 331.9 & 183.6 & 161.1 \\
  3DGS-MCMC~\cite{Kheradmand2024GSasMCMC} & 1395.4 & 1229.9 & 1123.4 & 354.8 & 283.8 & 425.7 & 307.5 & 614.9 & 260.2 & 804.1 & 591.3 \\
  \rowcolor{black!8}\quad + \textbf{Painter's GS} & 1402.1 & 1242.2 & 1127.7 & 399.5 & 381.3 & 566.5 & 430.3 & 661.4 & 340.0 & 832.2 & 600.5 \\
  DBS (30k)~\cite{Liu2025DBS} & \phantom{0}686.6 & \phantom{0}572.2 & \phantom{0}515.0 & 171.7 & 171.7 & 171.7 & 171.7 & 286.1 & 114.4 & 400.5 & 286.1 \\
  \rowcolor{black!8}\quad + \textbf{Painter's GS} & \phantom{0}691.2 & \phantom{0}591.5 & \phantom{0}526.0 & 207.7 & 256.6 & 211.2 & 267.9 & 304.8 & 207.4 & 418.6 & 295.4 \\
  AuGS~\cite{Yang2026AuGS} & 1403.9 & 1237.5 & 1130.7 & 357.2 & 285.9 & 428.6 & 309.7 & 618.1 & 261.8 & 809.7 & 595.4 \\
  \rowcolor{black!8}\quad + \textbf{Painter's GS} & 1419.8 & 1278.3 & 1140.1 & 427.5 & 398.1 & 594.7 & 459.1 & 697.4 & 356.4 & 864.3 & 621.5 \\
  ResGS~\cite{Lyu2025ResGS} & \phantom{0}976.5 & \phantom{0}929.9 & \phantom{0}804.7 & 445.5 & 365.8 & 466.6 & 365.6 & 347.0 & 356.1 & 782.1 & 389.1 \\
  \rowcolor{black!8}\quad + \textbf{Painter's GS} & 1042.8 & 1051.5 & \phantom{0}799.7 & 505.4 & 465.9 & 627.5 & 452.4 & 428.5 & 469.7 & 823.3 & 433.0 \\
  \CBottomrule
  \end{tabular}%
  }%
  \setlength{\tabcolsep}{0pt}\sbox0{\storbody}%
  \setlength{\tabcolsep}{\dimexpr(\textwidth-\wd0)/24\relax}%
  \storbody
\end{table*}

\begin{table*}[t]
  \centering
  \caption{\textbf{Per-scene training time$\downarrow$.}}
  \label{tab:suppl_train}

  \scriptsize

  \def\trainbody{%
  \SceneWidths
  \begin{tabular}{l *{7}{w{c}{\ColMN}} *{2}{w{c}{\ColTT}} *{2}{w{c}{\ColDB}}}
  \toprule
  \textbf{Dataset}
  & \multicolumn{7}{c}{\textbf{Mip-NeRF360}}
  & \multicolumn{2}{c}{\textbf{Tanks\&Temples}}
  & \multicolumn{2}{c}{\textbf{Deep Blending}} \\
  \cmidrule(lr){2-8} \cmidrule(lr){9-10} \cmidrule(lr){11-12}
  \textbf{Method}
  & bicycle & garden & stump & room & counter & kitchen & bonsai
  & truck & train & drjohnson & playroom \\
  \midrule
  3DGS~\cite{Kerbl2023GaussianSplatting} & 23m48s & 21m05s & 20m01s & 17m08s & 16m02s & 19m35s & 13m40s & 12m47s & 10m08s & 22m15s & 16m14s \\
  \rowcolor{black!8}\quad + \textbf{Painter's GS} & 20m19s & 17m56s & 17m51s & \phantom{0}9m17s & 10m39s & 15m05s & 10m48s & 11m53s & \phantom{0}9m15s & 13m54s & \phantom{0}9m48s \\
  Scaffold-GS~\cite{Lu2024ScaffoldGS} & 13m22s & 13m18s & 11m02s & 15m57s & 18m02s & 20m42s & 14m25s & 10m21s & 10m02s & 13m42s & 12m52s \\
  \rowcolor{black!8}\quad + \textbf{Painter's GS} & 10m26s & 10m05s & \phantom{0}8m34s & \phantom{0}7m35s & 10m25s & 14m52s & 10m31s & \phantom{0}7m43s & \phantom{0}7m42s & \phantom{0}6m29s & \phantom{0}6m20s \\
  Mip-Splatting~\cite{Yu2024MipSplatting} & 40m37s & 33m10s & 28m51s & 20m28s & 19m18s & 23m00s & 18m30s & 18m20s & 12m27s & 25m58s & 20m26s \\
  \rowcolor{black!8}\quad + \textbf{Painter's GS} & 35m31s & 28m54s & 25m33s & 12m28s & 13m22s & 19m01s & 13m32s & 17m18s & 10m50s & 18m11s & 13m49s \\
  IBGS~\cite{Nguyen2025IBGS} & 44m48s & 44m31s & 40m16s & 58m07s & 58m05s & 60m50s & 56m59s & 24m05s & 21m26s & 44m31s & 39m38s \\
  \rowcolor{black!8}\quad + \textbf{Painter's GS} & 39m50s & 38m35s & 36m15s & 48m20s & 48m09s & 52m19s & 49m30s & 21m54s & 20m45s & 35m48s & 30m53s \\
  SSS~\cite{Zhu2025StudentSplatting} & 30m39s & 46m27s & 17m06s & 49m54s & 52m18s & 60m02s & 44m26s & 40m20s & 24m38s & 19m34s & 18m04s \\
  \rowcolor{black!8}\quad + \textbf{Painter's GS} & 22m18s & 35m38s & 11m49s & 25m14s & 26m54s & 36m25s & 22m58s & 31m21s & 17m11s & \phantom{0}7m45s & \phantom{0}7m33s \\
  3DGS-MCMC~\cite{Kheradmand2024GSasMCMC} & 39m36s & 38m37s & 32m11s & 26m16s & 24m41s & 28m15s & 22m26s & 21m37s & 11m34s & 27m04s & 25m05s \\
  \rowcolor{black!8}\quad + \textbf{Painter's GS} & 34m06s & 33m40s & 26m56s & 12m45s & 14m00s & 20m11s & 14m37s & 18m39s & 10m19s & 19m48s & 15m20s \\
  DBS (30k)~\cite{Liu2025DBS} & 27m59s & 25m15s & 21m09s & 13m57s & 16m47s & 15m10s & 13m16s & 14m14s & \phantom{0}7m01s & 18m21s & 12m25s \\
  \rowcolor{black!8}\quad + \textbf{Painter's GS} & 22m24s & 22m11s & 18m01s & 11m36s & 15m04s & 13m18s & 12m38s & 12m37s & \phantom{0}8m19s & 14m22s & 10m38s \\
  AuGS~\cite{Yang2026AuGS} & 47m58s & 45m47s & 35m34s & 40m35s & 31m41s & 38m46s & 35m52s & 37m42s & 30m40s & 42m09s & 33m29s \\
  \rowcolor{black!8}\quad + \textbf{Painter's GS} & 45m34s & 44m57s & 33m36s & 29m53s & 29m12s & 37m58s & 30m29s & 32m24s & 24m51s & 34m37s & 27m23s \\
  ResGS~\cite{Lyu2025ResGS} & 22m48s & 22m26s & 19m01s & 18m49s & 17m39s & 20m43s & 18m08s & 11m16s & 12m08s & 20m32s & 12m58s \\
  \rowcolor{black!8}\quad + \textbf{Painter's GS} & 20m40s & 21m06s & 16m22s & 12m51s & 13m28s & 17m43s & 12m50s & 10m30s & 11m35s & 17m03s & \phantom{0}9m43s \\
  \CBottomrule
  \end{tabular}%
  }%
  \setlength{\tabcolsep}{0pt}\sbox0{\trainbody}%
  \setlength{\tabcolsep}{\dimexpr(\textwidth-\wd0)/24\relax}%
  \trainbody
\end{table*}

\section{Per-Scene Ablation}
\label{sec:suppl_ablation}

\crefrange{tab:suppl_ablation}{tab:suppl_abl_train} present every column of
Table~3 of the paper per scene.

\begin{table*}[t]
  \centering
  \caption{\textbf{Per-scene ablation (PSNR$\uparrow$) on Mip-NeRF360.}}
  \label{tab:suppl_ablation}

  \scriptsize

  \def\ablbodyps{%
  \begin{tabular}{l ccccccc}
  \toprule
  \textbf{Method}
  & bicycle & garden & stump & room & counter & kitchen & bonsai \\
  \midrule
  ResGS~\cite{Lyu2025ResGS} & 26.10 & 28.29 & 27.53 & 32.82 & 29.60 & 32.52 & 32.96 \\
  ResGS (matched storage) & 26.08 & 28.29 & 27.54 & 32.87 & 29.68 & 32.51 & 33.11 \\
  \CSpecialrule
  3D $\alpha$-blending & 26.36 & 28.42 & 28.01 & 32.98 & 29.50 & 32.60 & 32.94 \\
  SH color (3DGS) & 26.24 & 28.66 & 27.85 & 33.22 & 30.19 & 32.96 & 33.85 \\
  Color range $(0,1)$ & 26.50 & 28.45 & 28.02 & 33.00 & 29.49 & 32.55 & 32.95 \\
  Color range $(-1,1)$ & 26.57 & 28.76 & 28.12 & 33.29 & 30.28 & 33.17 & 34.09 \\
  SfM init & 26.54 & 28.73 & 28.15 & 33.32 & 30.06 & 33.18 & 33.81 \\
  Matched anchor count & 26.54 & 28.71 & 28.11 & 33.46 & 30.54 & 33.29 & 33.85 \\
  Base LR $\times 0$ (frozen) & 26.21 & 28.41 & 27.78 & 33.27 & 30.43 & 32.99 & 33.90 \\
  Base LR $\times 1$ (unchanged) & 26.27 & 28.59 & 27.71 & 33.43 & 30.82 & 33.14 & 34.13 \\
  \CSpecialrule
  \rowcolor{black!8}ResGS + \textbf{Painter's GS (Full)} & 26.54 & 28.71 & 28.11 & 33.52 & 30.87 & 33.38 & 34.44 \\
  \CBottomrule
  \end{tabular}%
  }%
  \setlength{\tabcolsep}{0pt}\sbox0{\ablbodyps}%
  \setlength{\tabcolsep}{\dimexpr(\textwidth-\wd0)/16\relax}%
  \ablbodyps
\end{table*}

\begin{table*}[t]
  \centering
  \caption{\textbf{Per-scene ablation (SSIM$\uparrow$) on Mip-NeRF360.}}
  \label{tab:suppl_ablation_ssim}

  \scriptsize

  \def\ablbodyssim{%
  \begin{tabular}{l ccccccc}
  \toprule
  \textbf{Method}
  & bicycle & garden & stump & room & counter & kitchen & bonsai \\
  \midrule
  ResGS~\cite{Lyu2025ResGS} & 0.811 & 0.887 & 0.817 & 0.939 & 0.926 & 0.941 & 0.955 \\
  ResGS (matched storage) & 0.811 & 0.887 & 0.818 & 0.939 & 0.927 & 0.942 & 0.956 \\
  \CSpecialrule
  3D $\alpha$-blending & 0.820 & 0.890 & 0.830 & 0.942 & 0.927 & 0.942 & 0.956 \\
  SH color (3DGS) & 0.816 & 0.889 & 0.823 & 0.939 & 0.928 & 0.942 & 0.956 \\
  Color range $(0,1)$ & 0.822 & 0.890 & 0.830 & 0.942 & 0.927 & 0.942 & 0.956 \\
  Color range $(-1,1)$ & 0.822 & 0.890 & 0.828 & 0.943 & 0.930 & 0.943 & 0.958 \\
  SfM init & 0.822 & 0.890 & 0.829 & 0.943 & 0.928 & 0.943 & 0.957 \\
  Matched anchor count & 0.822 & 0.890 & 0.828 & 0.943 & 0.930 & 0.943 & 0.958 \\
  Base LR $\times 0$ (frozen) & 0.810 & 0.883 & 0.818 & 0.940 & 0.925 & 0.940 & 0.956 \\
  Base LR $\times 1$ (unchanged) & 0.813 & 0.888 & 0.817 & 0.943 & 0.930 & 0.942 & 0.957 \\
  \CSpecialrule
  \rowcolor{black!8}ResGS + \textbf{Painter's GS (Full)} & 0.822 & 0.890 & 0.828 & 0.944 & 0.931 & 0.943 & 0.959 \\
  \CBottomrule
  \end{tabular}%
  }%
  \setlength{\tabcolsep}{0pt}\sbox0{\ablbodyssim}%
  \setlength{\tabcolsep}{\dimexpr(\textwidth-\wd0)/16\relax}%
  \ablbodyssim
\end{table*}

\begin{table*}[t]
  \centering
  \caption{\textbf{Per-scene ablation (LPIPS$\downarrow$) on Mip-NeRF360.}}
  \label{tab:suppl_ablation_lpips}

  \scriptsize

  \def\ablbodylpips{%
  \begin{tabular}{l ccccccc}
  \toprule
  \textbf{Method}
  & bicycle & garden & stump & room & counter & kitchen & bonsai \\
  \midrule
  ResGS~\cite{Lyu2025ResGS} & 0.149 & 0.083 & 0.164 & 0.159 & 0.150 & 0.099 & 0.147 \\
  ResGS (matched storage) & 0.148 & 0.082 & 0.164 & 0.158 & 0.147 & 0.097 & 0.145 \\
  \CSpecialrule
  3D $\alpha$-blending & 0.151 & 0.084 & 0.161 & 0.157 & 0.152 & 0.099 & 0.148 \\
  SH color (3DGS) & 0.149 & 0.082 & 0.161 & 0.156 & 0.147 & 0.097 & 0.144 \\
  Color range $(0,1)$ & 0.151 & 0.084 & 0.161 & 0.157 & 0.152 & 0.099 & 0.148 \\
  Color range $(-1,1)$ & 0.150 & 0.083 & 0.161 & 0.155 & 0.147 & 0.097 & 0.144 \\
  SfM init & 0.150 & 0.084 & 0.161 & 0.157 & 0.150 & 0.098 & 0.147 \\
  Matched anchor count & 0.150 & 0.083 & 0.161 & 0.156 & 0.148 & 0.097 & 0.146 \\
  Base LR $\times 0$ (frozen) & 0.163 & 0.091 & 0.172 & 0.160 & 0.149 & 0.100 & 0.142 \\
  Base LR $\times 1$ (unchanged) & 0.148 & 0.082 & 0.163 & 0.154 & 0.143 & 0.097 & 0.143 \\
  \CSpecialrule
  \rowcolor{black!8}ResGS + \textbf{Painter's GS (Full)} & 0.150 & 0.083 & 0.161 & 0.155 & 0.143 & 0.097 & 0.142 \\
  \CBottomrule
  \end{tabular}%
  }%
  \setlength{\tabcolsep}{0pt}\sbox0{\ablbodylpips}%
  \setlength{\tabcolsep}{\dimexpr(\textwidth-\wd0)/16\relax}%
  \ablbodylpips
\end{table*}

\begin{table*}[t]
  \centering
  \caption{\textbf{Per-scene ablation (FPS$\uparrow$ under the original renderer) on Mip-NeRF360.}}
  \label{tab:suppl_abl_fps_orig}

  \scriptsize

  \def\ablbodyfo{%
  \begin{tabular}{l ccccccc}
  \toprule
  \textbf{Method}
  & bicycle & garden & stump & room & counter & kitchen & bonsai \\
  \midrule
  ResGS~\cite{Lyu2025ResGS} & 86.3 & 96.1 & 111.3 & 126.9 & 122.7 & 117.3 & 127.2 \\
  ResGS (matched storage) & 87.8 & 85.4 & 102.7 & 118.2 & 112.2 & \phantom{0}97.1 & 107.5 \\
  \CSpecialrule
  3D $\alpha$-blending & 38.8 & 75.6 & \phantom{0}95.3 & \phantom{0}86.5 & \phantom{0}95.9 & \phantom{0}88.0 & \phantom{0}95.5 \\
  SH color (3DGS) & 58.8 & 62.6 & \phantom{0}60.4 & \phantom{0}93.4 & \phantom{0}69.6 & \phantom{0}68.8 & \phantom{0}61.4 \\
  Color range $(0,1)$ & 66.0 & 69.0 & \phantom{0}88.7 & \phantom{0}83.7 & \phantom{0}86.7 & \phantom{0}79.7 & \phantom{0}79.8 \\
  Color range $(-1,1)$ & 65.6 & 62.2 & \phantom{0}83.5 & \phantom{0}78.6 & \phantom{0}77.4 & \phantom{0}62.5 & \phantom{0}77.8 \\
  SfM init & 62.8 & 63.4 & \phantom{0}81.7 & \phantom{0}77.4 & \phantom{0}76.3 & \phantom{0}64.5 & \phantom{0}74.7 \\
  Matched anchor count & 64.1 & 60.9 & \phantom{0}84.8 & \phantom{0}76.4 & \phantom{0}72.3 & \phantom{0}65.6 & \phantom{0}73.3 \\
  Base LR $\times 0$ (frozen) & 62.7 & 64.5 & \phantom{0}73.9 & \phantom{0}76.1 & \phantom{0}62.9 & \phantom{0}49.7 & \phantom{0}59.7 \\
  Base LR $\times 1$ (unchanged) & 86.9 & 85.3 & \phantom{0}95.7 & 110.9 & \phantom{0}88.9 & \phantom{0}81.5 & \phantom{0}90.9 \\
  \CSpecialrule
  \rowcolor{black!8}ResGS + \textbf{Painter's GS (Full)} & 64.1 & 60.9 & \phantom{0}84.8 & \phantom{0}76.3 & \phantom{0}65.0 & \phantom{0}56.8 & \phantom{0}69.5 \\
  \CBottomrule
  \end{tabular}%
  }%
  \setlength{\tabcolsep}{0pt}\sbox0{\ablbodyfo}%
  \setlength{\tabcolsep}{\dimexpr(\textwidth-\wd0)/16\relax}%
  \ablbodyfo
\end{table*}

\begin{table*}[t]
  \centering
  \caption{\textbf{Per-scene ablation (FPS$\uparrow$ under our renderer) on Mip-NeRF360.}}
  \label{tab:suppl_abl_fps_ours}

  \scriptsize

  \def\ablbodyfu{%
  \begin{tabular}{l ccccccc}
  \toprule
  \textbf{Method}
  & bicycle & garden & stump & room & counter & kitchen & bonsai \\
  \midrule
  ResGS~\cite{Lyu2025ResGS} & 346.6 & 356.2 & 438.1 & 564.2 & 485.4 & 409.3 & 553.4 \\
  ResGS (matched storage) & 336.1 & 317.1 & 441.4 & 496.5 & 414.6 & 310.9 & 468.1 \\
  \CSpecialrule
  3D $\alpha$-blending & 292.4 & 291.8 & 404.1 & 460.9 & 413.9 & 333.2 & 465.6 \\
  SH color (3DGS) & 249.8 & 255.0 & 320.7 & 442.3 & 319.0 & 275.5 & 327.9 \\
  Color range $(0,1)$ & 286.2 & 290.6 & 399.3 & 464.6 & 411.4 & 333.9 & 469.2 \\
  Color range $(-1,1)$ & 273.5 & 205.5 & 364.8 & 426.1 & 354.1 & 209.5 & 359.8 \\
  SfM init & 255.3 & 221.8 & 356.5 & 444.5 & 298.4 & 209.8 & 322.7 \\
  Matched anchor count & 254.1 & 206.3 & 352.4 & 418.9 & 270.2 & 216.1 & 298.8 \\
  Base LR $\times 0$ (frozen) & 250.2 & 212.7 & 354.7 & 269.5 & 181.7 & 124.9 & 166.2 \\
  Base LR $\times 1$ (unchanged) & 367.2 & 347.5 & 443.8 & 448.4 & 276.8 & 226.6 & 310.0 \\
  \CSpecialrule
  \rowcolor{black!8}ResGS + \textbf{Painter's GS (Full)} & 254.1 & 206.3 & 352.4 & 385.8 & 224.6 & 173.5 & 264.7 \\
  \CBottomrule
  \end{tabular}%
  }%
  \setlength{\tabcolsep}{0pt}\sbox0{\ablbodyfu}%
  \setlength{\tabcolsep}{\dimexpr(\textwidth-\wd0)/16\relax}%
  \ablbodyfu
\end{table*}

\begin{table*}[t]
  \centering
  \caption{\textbf{Per-scene ablation (storage$\downarrow$, MB) on Mip-NeRF360.}}
  \label{tab:suppl_abl_storage}

  \scriptsize

  \def\ablbodyst{%
  \begin{tabular}{l ccccccc}
  \toprule
  \textbf{Method}
  & bicycle & garden & stump & room & counter & kitchen & bonsai \\
  \midrule
  ResGS~\cite{Lyu2025ResGS} & \phantom{0}976.5 & \phantom{0}929.9 & 804.7 & 445.5 & 365.8 & 466.6 & 365.6 \\
  ResGS (matched storage) & 1042.7 & 1052.0 & 798.8 & 505.8 & 467.1 & 628.7 & 452.5 \\
  \CSpecialrule
  3D $\alpha$-blending & 1049.9 & 1042.4 & 801.6 & 477.4 & 396.1 & 520.8 & 388.7 \\
  SH color (3DGS) & 1181.3 & 1130.1 & 917.2 & 565.8 & 479.6 & 589.2 & 513.3 \\
  Color range $(0,1)$ & 1040.3 & 1039.9 & 798.6 & 475.3 & 394.8 & 517.3 & 388.3 \\
  Color range $(-1,1)$ & 1040.6 & 1044.6 & 802.9 & 492.3 & 417.4 & 607.7 & 420.9 \\
  SfM init & 1040.9 & 1049.2 & 803.0 & 478.0 & 417.4 & 560.6 & 408.8 \\
  Matched anchor count & 1042.8 & 1051.5 & 799.7 & 481.2 & 420.1 & 561.3 & 412.9 \\
  Base LR $\times 0$ (frozen) & 1171.7 & 1147.7 & 905.4 & 632.9 & 538.8 & 720.5 & 593.2 \\
  Base LR $\times 1$ (unchanged) & \phantom{0}905.9 & \phantom{0}867.6 & 760.1 & 433.1 & 394.2 & 507.6 & 400.4 \\
  \CSpecialrule
  \rowcolor{black!8}ResGS + \textbf{Painter's GS (Full)} & 1042.8 & 1051.5 & 799.7 & 505.4 & 465.9 & 627.5 & 452.4 \\
  \CBottomrule
  \end{tabular}%
  }%
  \setlength{\tabcolsep}{0pt}\sbox0{\ablbodyst}%
  \setlength{\tabcolsep}{\dimexpr(\textwidth-\wd0)/16\relax}%
  \ablbodyst
\end{table*}

\begin{table*}[t]
  \centering
  \caption{\textbf{Per-scene ablation (training time$\downarrow$) on Mip-NeRF360.}}
  \label{tab:suppl_abl_train}

  \scriptsize

  \def\ablbodytr{%
  \begin{tabular}{l ccccccc}
  \toprule
  \textbf{Method}
  & bicycle & garden & stump & room & counter & kitchen & bonsai \\
  \midrule
  ResGS~\cite{Lyu2025ResGS} & 22m48s & 22m26s & 19m01s & 18m49s & 17m39s & 20m43s & 18m08s \\
  ResGS (matched storage) & 24m28s & 25m06s & 19m29s & 20m26s & 20m17s & 25m01s & 20m14s \\
  \CSpecialrule
  3D $\alpha$-blending & 20m02s & 20m00s & 15m24s & 12m06s & 11m16s & 14m12s & 11m14s \\
  SH color (3DGS) & 21m15s & 20m59s & 17m22s & 12m32s & 13m09s & 15m32s & 13m39s \\
  Color range $(0,1)$ & 20m13s & 20m12s & 15m57s & 12m14s & 11m16s & 14m18s & 11m09s \\
  Color range $(-1,1)$ & 20m37s & 20m43s & 16m18s & 12m43s & 12m18s & 17m04s & 12m09s \\
  SfM init & 20m27s & 20m39s & 15m57s & 12m40s & 11m55s & 15m48s & 12m11s \\
  Matched anchor count & 20m40s & 21m06s & 16m22s & 12m49s & 12m29s & 15m37s & 12m23s \\
  Base LR $\times 0$ (frozen) & 21m26s & 21m06s & 16m43s & 13m27s & 14m30s & 20m34s & 15m23s \\
  Base LR $\times 1$ (unchanged) & 18m25s & 18m27s & 15m20s & 11m38s & 11m41s & 15m23s & 12m02s \\
  \CSpecialrule
  \rowcolor{black!8}ResGS + \textbf{Painter's GS (Full)} & 20m40s & 21m06s & 16m22s & 12m51s & 13m28s & 17m43s & 12m50s \\
  \CBottomrule
  \end{tabular}%
  }%
  \setlength{\tabcolsep}{0pt}\sbox0{\ablbodytr}%
  \setlength{\tabcolsep}{\dimexpr(\textwidth-\wd0)/16\relax}%
  \ablbodytr
\end{table*}

\end{document}